\PassOptionsToPackage{table}{xcolor}
\documentclass{arxivpreprint}

\usepackage{amsmath}
\usepackage{amssymb}
\usepackage{newtxtt}
\usepackage{amsmath,amsfonts,bm}

\def\eqref#1{equation~\ref{#1}}

\def\1{\bm{1}}

\DeclareMathAlphabet{\mathsfit}{\encodingdefault}{\sfdefault}{m}{sl}
\SetMathAlphabet{\mathsfit}{bold}{\encodingdefault}{\sfdefault}{bx}{n}

\usepackage{url}
\usepackage{siunitx}
\usepackage{adjustbox}
\usepackage{arydshln}
\usepackage{float}
\usepackage{needspace}
\definecolor{LangCol}{HTML}{8CC0CA}
\definecolor{UndCol}{HTML}{AABEB0}
\definecolor{GenCol}{HTML}{D8BC89}
\definecolor{OursCol}{HTML}{1B7A7A}
\definecolor{LangText}{HTML}{457CA3}
\definecolor{UndText}{HTML}{538061}
\definecolor{GenText}{HTML}{947131}
\definecolor{RevCol}{HTML}{1F4FD1}
\definecolor{RevColB}{HTML}{B0127A}
\DeclareRobustCommand{\rev}[1]{#1}
\newenvironment{revblock}{}{}
\DeclareRobustCommand{\revb}[1]{#1}
\definecolor{DelCol}{HTML}{D62728}

\title{Unified Continuous Diffusion \newline for Multimodal Modeling}

\author[1,5,*]{Jiho Park}
\author[1,*]{Sanghyun Lee}
\author[2]{Junwan Kim}
\author[1]{Seonghu Jeon}
\author[3,5]{Seungyeon Back}
\author[4]{Jungbin Cho}
\author[5,\dagger]{Deva Ramanan}
\author[1,\dagger]{Seungryong Kim}

\affiliation[1]{\mbox{KAIST}}
\affiliation[2]{\mbox{New York University}}
\affiliation[3]{\mbox{Hanyang University}}
\affiliation[4]{\mbox{University of Pennsylvania}}
\affiliation[5]{\mbox{Carnegie Mellon University}}

\contribution[*]{Equal contribution}
\contribution[\dagger]{Equal advising}

\abstract{

Recent unified multimodal models (UMMs) unify the modalities but not how they are generated: they model language with autoregressive next-token prediction and vision with continuous diffusion, two distinct objectives that can compete during joint training.
Advances in continuous diffusion language models have recently made it practical to generate text much like images, by denoising continuous text latents in parallel.
We study \textbf{Unified Continuous Diffusion}, a UMM that generates both text and images with continuous diffusion, examining whether it eases this competition and how its language modeling behaves on multimodal tasks.
Comparing it with autoregressive and discrete diffusion language modeling under controlled pretraining from scratch, we find that
(i) unifying the generative modeling eases joint optimization, aligning language and vision gradients, and the model also achieves better visual generation than both baselines (74.0 vs.\ 65.2 on DPG-Bench for autoregressive);
(ii) continuous diffusion and autoregressive language modeling excel at different tasks: Unified Continuous Diffusion leads on VQA, especially on Vision-Centric benchmarks (+13.2 points), while autoregressive modeling leads on language generation, short captioning, and OCR; and
(iii) Unified Continuous Diffusion fills longer captions with visual detail, whereas autoregressive captions plateau and become repetitive (CAPTURE +1.9 vs.\ $-$0.2 from 128 to 256 tokens; 4-gram repetition 0.4\% vs.\ 47.0\% at 256 tokens).
We further analyze inference-time control and the choice of language latent space.
We hope these findings motivate exploring diverse generative modeling methods for multimodal models.
}

\metadata{\href{https://cvlab-kaist.github.io/Unified-Continuous-Diffusion/}{https://cvlab-kaist.github.io/Unified-Continuous-Diffusion}}

\begin{document}

\vspace*{-1.0cm}
\maketitle
\begin{figure}[h]
    \centering
    \includegraphics[width=\linewidth]{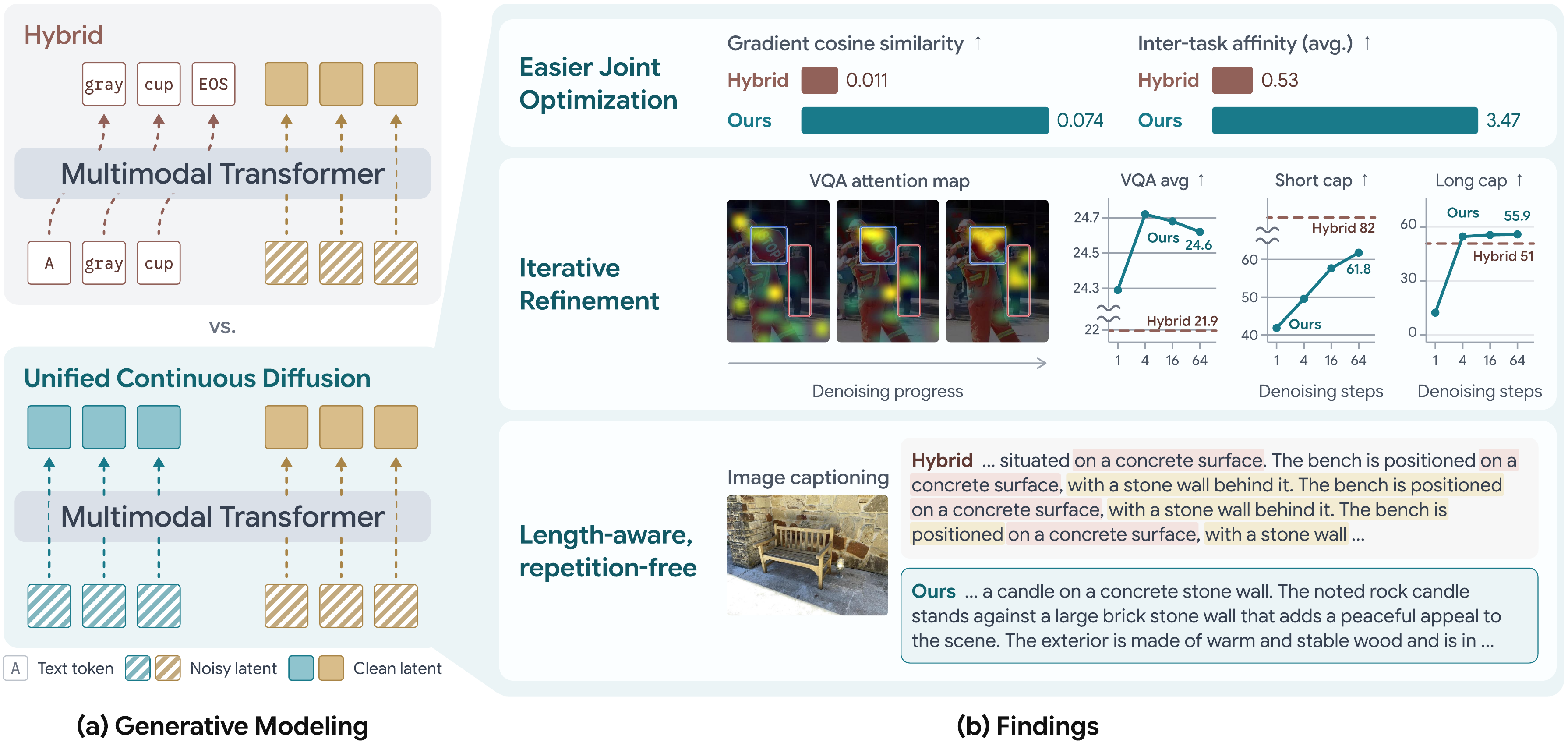}
    \caption{
        \textbf{Unified Continuous Diffusion} denoises both text and image latents with continuous diffusion, whereas \textbf{Hybrid}, a widely used design~\citep{zhou2025transfusion,deng2025emerging,fu2026lance,xie2026show,ma2025janusflow}, generates text autoregressively instead.
        We provide a deeper analysis in the paper, including comparisons with masked discrete diffusion and different language latent spaces.
    }
    \label{fig:method}
\end{figure}

\newpage
\section{Introduction}

Unified multimodal models (UMMs) aim to generate both text and images within a single model.
Most recent UMMs~\citep{zhou2025transfusion,deng2025emerging,fu2026lance,xie2026show,ma2025janusflow} generate text autoregressively, as in large language models~\citep{brown2020language,touvron2023llama,yang2025qwen3}, and images with continuous diffusion, as in recent text-to-image/video models~\citep{rombach2022high,peebles2023scalable,esser2024scaling,labs2025flux,kong2024hunyuanvideo,wan2025wan}.
This hybrid design requires a single model to optimize two distinct objectives, discrete next-token prediction for language and continuous denoising for vision, which can \emph{compete} with each other during joint optimization~\citep{deng2025emerging}.
Some UMMs instead unify the generative modeling by quantizing images into discrete tokens and modeling both modalities with next-token prediction~\citep{team2024chameleon,wang2024emu3} or masked token prediction~\citep{yang2026mmada,xin2025lumina}.
However, this gives up continuous diffusion for vision, which remains the dominant paradigm for visual generation given its proven performance and scalability.
To unify the generative modeling while keeping continuous diffusion for vision, can language also be modeled with continuous diffusion?

Earlier unified models have explored this approach~\citep{bao2023one,xu2023versatile}, generating text in the same way as images, by denoising continuous text latents.
However, continuous diffusion for language was still underexplored at the time~\citep{li2022diffusion,dieleman2022continuous,strudel2022selfconditionedembeddingdiffusiontext}, and its early methods still lagged behind autoregressive models~\citep{gulrajani2023likelihood}.
Recently, as improved modeling recipes have narrowed this gap~\citep{hu2026elf,yang2026continuous,guo2026continuous,jiang2026textldm,yang2026large,chavan2026large}, continuous diffusion language models have regained attention for their distinctive properties, such as few-step sampling~\citep{dieleman2026continuousdlms,yang2026large,chavan2026large} and global planning over the text sequence through parallel denoising~\citep{li2022diffusion}.
These advances motivate extending these models to multimodal settings (e.g., image-to-text), but their behavior in such settings remains less understood.

In this work, we study \textbf{Unified Continuous Diffusion} (Fig.~\ref{fig:method}), which models both language and vision with continuous diffusion in a single UMM.
For vision, images are denoised in the latent space of a representation autoencoder (RAE)~\citep{zheng2026diffusion} with a frozen SigLIP2 encoder~\citep{tschannen2025siglip}.
For language, we adopt ELF~\citep{hu2026elf}, a recent flow matching-based language model operating in the embedding space of a frozen T5 Encoder~\citep{raffel2020exploring}.
Unlike block-wise diffusion language models~\citep{arriola2025block,yang2026large,guo2026continuous}, it jointly denoises the entire text sequence of a given length, which can facilitate global planning over the sequence~\citep{li2022diffusion}.

We ask two questions:
(i)~does sharing the generative modeling ease the competition between the language and vision objectives?
(ii)~how does continuous diffusion language modeling behave on multimodal tasks such as captioning and visual question answering (VQA)?
To answer them, we compare Unified Continuous Diffusion with two representative language modeling baselines: autoregressive, and masked discrete diffusion.
We train all models from scratch with the same 1.3B-parameter transformer backbone, vision modeling, training data, and token budget (30B tokens), varying only the language modeling.
Each model is trained and evaluated on language (text-to-text), visual understanding (image-to-text), and visual generation (text-to-image).
We further analyze inference-time control over denoising steps, classifier-free guidance, and target length (Sec.~\ref{sec:cd_inference_behavior}).

Our main findings are as follows:
\begin{itemize}
    \item \textbf{Unifying the generative modeling eases joint optimization} (Sec.~\ref{sec:joint_optimization}).
    Compared with both baselines, Unified Continuous Diffusion yields more aligned gradients between the language and vision objectives and better visual generation.
    \item \textbf{Continuous diffusion and autoregressive language modeling excel at different tasks} (Sec.~\ref{sec:cd_visual_understanding}).
    Unified Continuous Diffusion achieves the highest average VQA score, most notably on Vision-Centric benchmarks, and outperforms both baselines on long captioning (Fig.~\ref{fig:umm_comparison_main}).
    Autoregressive modeling, in contrast, remains stronger on language generation, short captioning, and OCR.
    \item \textbf{Unified Continuous Diffusion fills longer captions with visual detail, not repetition.}
    It outperforms both baselines on long captioning, and as the target length grows, its captions keep gaining detail, whereas autoregressive captions plateau and become repetitive (Figs.~\ref{fig:long_captioning_qual} and~\ref{fig:long_captioning_length_sweep}).
    \item \textbf{Ablation on language latent spaces} (Sec.~\ref{sec:ablation_language_latent}).
    (1)~With T5's vocabulary embeddings instead of its encoder features, the model performs comparably on most tasks.
    (2)~With a vision-aligned SigLIP2 latent, the model captions well despite weak language generation.
\end{itemize}

\section{Unified Continuous Diffusion Setup}
\label{sec:method}

\begin{figure}[t]
    \centering
    \includegraphics[width=\linewidth]{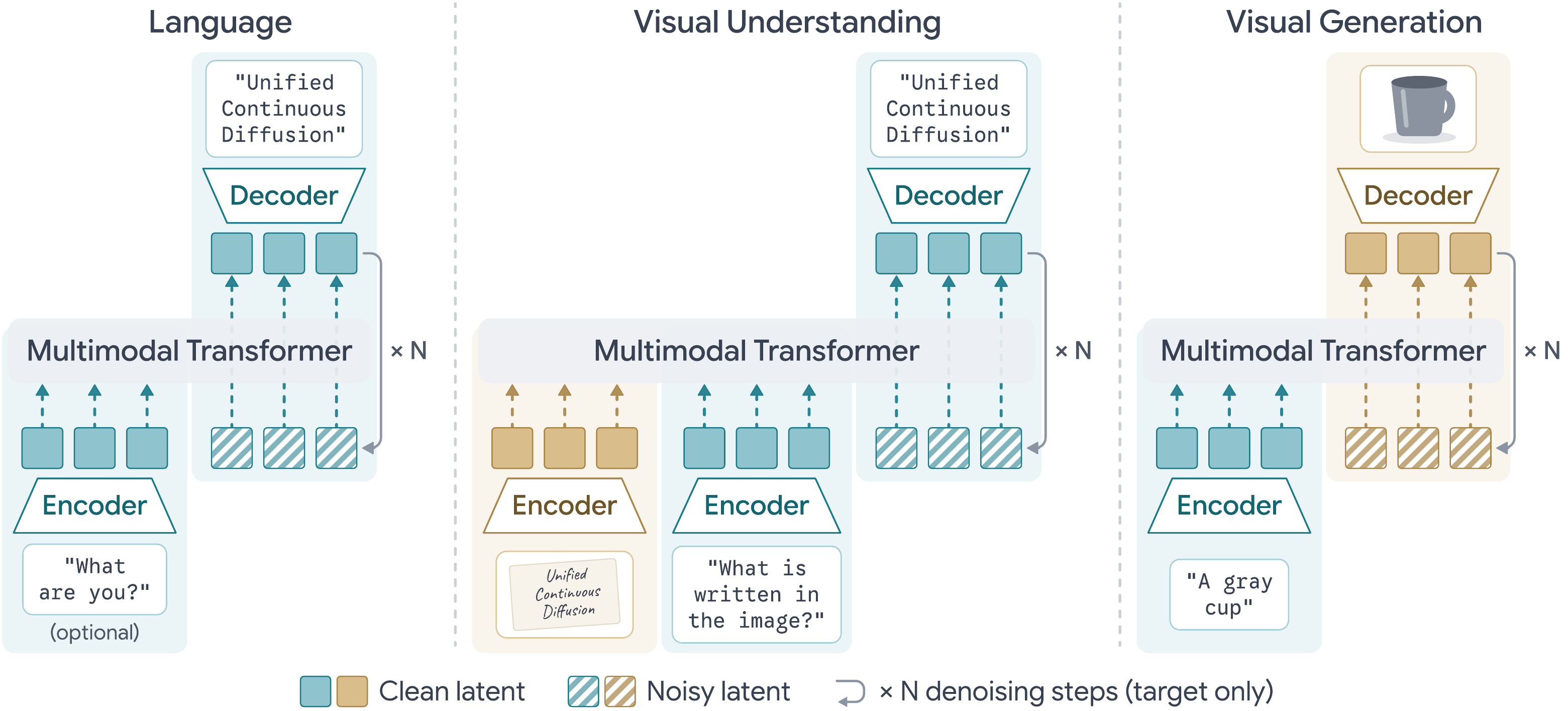}
    \caption{
        \textbf{Unified Continuous Diffusion for three multimodal tasks.}
        A shared multimodal transformer iteratively denoises noisy target latents
        given clean condition latents, using modality-specific encoders and decoders.
    }
    \label{fig:method_3tasks}
    \vspace{-8pt}
\end{figure}

Unified Continuous Diffusion encodes both images and text into continuous latents and generates them with a single transformer under a flow matching objective.
Following standard UMM settings, we consider three tasks (Fig.~\ref{fig:method_3tasks}):
(i)~\textit{language} (T2T), (ii)~\textit{visual understanding} (I2T), and (iii)~\textit{visual generation} (T2I).
In each task, the model denoises the target latents while attending to clean condition latents (e.g., the input image for I2T and the prompt for T2I).
See Appx.~\ref{app:related_work} for related work on unified multimodal models, representation autoencoders, and diffusion language models, and Appx.~\ref{app:exp_details} for implementation details.

\paragraph{Flow matching with $x$-prediction.}
We train diffusion models with a flow matching objective~\citep{lipman2022flow,liu2022flow}.
Let $\mathbf{x}_t = t\,\mathbf{x}_1 + (1-t)\,\mathbf{x}_0$ denote the noised data at time $t\in[0,1]$, where $\mathbf{x}_1$ is clean data and \revb{$\mathbf{x}_0\sim\mathcal{N}(0,s^2\mathbf{I})$ is noise with noise scale $s$}.
Since we use high-dimensional latent spaces for both vision and language (e.g., SigLIP2, T5), we adopt $x$-prediction, which is more effective than velocity or noise prediction in high-dimensional spaces~\citep{li2026back,tong2026beyond}.
The model predicts $\hat{\mathbf{x}}_\theta(\mathbf{x}_t, t)$, and the loss is computed in velocity space, with the predicted velocity $\hat{\mathbf{v}}_\theta = (\hat{\mathbf{x}}_\theta - \mathbf{x}_t)/(1{-}t)$ and target velocity $\mathbf{v} = (\mathbf{x}_1 - \mathbf{x}_t)/(1{-}t)$,
where $1{-}t$ is clipped to a minimum of $0.05$ for numerical stability~\citep{li2026back}.
The training objective is:
\begin{equation}
    \mathcal{L}_{\text{flow}} = \mathbb{E}_{t,\mathbf{x}_0,\mathbf{x}_1} \left\| \hat{\mathbf{v}}_\theta(\mathbf{x}_t, t) - \mathbf{v} \right\|^2.
\label{eq:flow_matching}
\end{equation}
\revb{Timestep distributions and noise scales are set per modality (Appx.~\ref{app:train_hparams}).}

\paragraph{Vision modeling.}
RAE representations are effective for both visual generation and understanding, allowing a single visual encoder to serve both tasks~\citep{tong2026beyond}.
We therefore use a single RAE~\citep{zheng2026diffusion} with a frozen SigLIP2~\citep{tschannen2025siglip} vision encoder to simplify visual modeling.
Images are encoded by the SigLIP2 encoder, and a trained frozen decoder reconstructs images from these latents.
For visual generation, these latents are generated with text conditioning.
For visual understanding, the model generates text latents conditioned on these visual latents.

\paragraph{Language modeling.}
The language modeling component generates text for both \textit{language} and \textit{visual understanding} tasks; the latter additionally conditions on visual inputs.
We adopt ELF~\citep{hu2026elf}, a flow matching based language model that has shown effective generation in high-dimensional latent spaces and supports denoising over long sequences.
Following ELF, \revb{a frozen} pretrained T5 Encoder~\citep{raffel2020exploring} \revb{maps each text token to a continuous latent} by default.
\revb{A single shared-weight network serves as both denoiser and decoder: in a decoding mode, trained with a cross-entropy loss on noise-augmented latents, it maps the final latents to tokens.
ELF further uses self-conditioning~\citep{chen2022analog, team2026diffusiongemma}, which feeds the previous clean-latent prediction back as an input.}
See Appx.~\ref{app:elf} for details.
Note that, unlike block-wise diffusion models~\citep{arriola2025block, yang2026large}, our model denoises the entire target text tokens fully in parallel with bidirectional attention.

\paragraph{Length-aware language generation.}
We train our model on variable-length targets, so it denoises all target text tokens in parallel with bidirectional attention, without EOS or padding tokens.
Since the exact target length is given before denoising, the model is aware of it, unlike causal autoregressive models, block-wise diffusion models~\citep{arriola2025block, yang2026large}, or diffusion models that fill a fixed-length block with EOS tokens~\citep{nie2026large}.
This allows the model to adapt its content to the given length (Figs.~\ref{fig:long_captioning_qual} and~\ref{fig:length_control}).

\paragraph{Training.}
Vision and language latent tokens are packed into a single sequence of segments, each an image or a text span (e.g., a question or an answer).
Attention is bidirectional within each segment and causal across segments~\citep{zhou2025transfusion,tong2026beyond}.
That is, the denoising segment attends to all preceding segments regardless of modality.
Both modalities are trained with the flow matching objective (Eq.~\ref{eq:flow_matching}).
The overall loss combines per-modality losses:
\begin{equation}
    \mathcal{L} = \lambda_v \,\mathcal{L}_{\text{vision}} + \lambda_l \,\mathcal{L}_{\text{language}}.
\end{equation}
We use $\lambda_v = \lambda_l = 1.0$ by default.

\newpage
\section{Experiments}
\label{sec:experiment}

We compare Unified Continuous Diffusion against UMMs with autoregressive and discrete diffusion language modeling (see Appx.~\ref{app:exp_details}). We fix vision modeling (Sec.~\ref{sec:method}) and vary only the language modeling method.
We train all models from scratch with the same dense backbone, training data, and loss weights ($\lambda_v = \lambda_l = 1$).

\subsection{Experimental Setup}
\label{sec:exp_setup}

\paragraph{Model Architecture.}
We use a single transformer backbone for both language and visual generation, training all models from scratch.
Following BAGEL~\citep{deng2025emerging}, we adopt the Qwen2.5-1.5B~\citep{qwen2025qwen2} architecture.
To study the effect of unification, we keep the backbone fully dense and shared across modalities, without modality-specific (MoT~\citep{liang2024mixture}) or expert (MoE) parameters.
Unified Continuous Diffusion has fewer total and trainable parameters than the baselines, as it replaces the large Qwen2.5 vocabulary embedding and LM head with a frozen T5 Encoder (Tab.~\ref{tab:param_count}).
We also train Unified Continuous Diffusion without T5 Encoder, using frozen T5 Vocab Embedding instead (\textit{w/o T5 Encoder} in Tab.~\ref{tab:umm_main}).

\paragraph{Optimization.}
We use AdamW~\citep{loshchilov2017decoupled}
with $\beta_1 = 0.9$, $\beta_2 = 0.95$, and a weight decay of 0.1. We use constant learning rate of $1 \times 10^{-4}$ after 1,000 steps of linear warmup.
We apply exponential moving average (EMA) update with a decay of 0.9999.
Notably, both the architecture and the optimization settings
follow standard practice for autoregressive modeling.

\paragraph{Training Data.}
We construct our training data from subsets of publicly available datasets covering all three tasks, with each batch comprising 0.5M tokens equally sampled from the three data sources.
All images are processed at a resolution of 224$\times$224, yielding 256 tokens per image.

(i)~\textit{language}: DCLM~\citep{li2024datacomp} subset, 25.6M documents. Documents are chunked into 512-token sequences for training.
Each text token sequence is split into a prefix condition and a denoising target, with the condition fraction sampled from~$\mathcal{U}(0.1, 0.9)$.

(ii)~\textit{visual understanding}: DCVLM~\citep{farina2026datacomp} subset, 56.2M samples, including both captioning and VQA data, which enables evaluation without additional fine-tuning.

(iii)~\textit{visual generation}: a mixture of 10 datasets, 10.0M images (5 real-image, 3 synthetic, and 2 text-rendering datasets), with captions provided by i1~\citep{zeng2026i1}.
Following standard diffusion practice, we set the unconditional generation probability to 0.1 for all tasks. See Appx.~\ref{app:exp_train_data} for details.

\paragraph{Evaluation. }
Detailed settings are in Appx.~\ref{app:eval} and sampling settings for continuous diffusion are in Tab.~\ref{tab:sampling_setup}.

(i)~\textit{language (text-to-text)}: Generative perplexity (PPL) of prefix-conditioned generation.
Given a prefix from unseen DCLM documents, the model generates a continuation, which is scored by GPT-2 Large~\citep{radford2019language}.

(ii)~\textit{visual understanding (image-to-text)}: \textbf{VQA} accuracy on 16 Cambrian benchmarks~\citep{tong2024cambrian} in four categories (General, Knowledge, OCR \& Chart, and Vision-Centric).
\textbf{Short Captioning} on 5K COCO Karpathy test images~\citep{lin2014microsoft, karpathy2014deep}, and \textbf{Long Captioning} on 5K DOCCI test images~\citep{onoe2024docci} and 4.9K DetailCaps~\citep{dong2024benchmarking}, with scores averaged over the two datasets.
We note that long captioning benchmarks have reference captions far longer than most of our training captions (Appx.~\ref{app:i2t-caption-length}).
We use task-specific prompts for short and long captioning (Appx.~\ref{app:eval})\rev{, adding a length instruction for AR on long captioning (Appx.~\ref{app:ar-length-instruction})}.
Captioning metrics cover agreement with reference captions (CIDEr~\citep{vedantam2015cider} and METEOR~\citep{banerjee2005meteor}); image--text alignment for short captions (CLIPScore~\citep{hessel2021clipscore}) and scene-graph matching against the references for long captions (CAPTURE~\citep{dong2024benchmarking}); and repetition (repeated 4-gram rate, rep-4).
For \textbf{generation length}, AR decodes until EOS, with a maximum of 32 tokens for VQA and 512 for captioning.
For both continuous and discrete diffusion, we set the generation length to one token for VQA (32 for OCRBench, matching the AR maximum) and to the median length of the reference captions in each dataset (Tab.~\ref{tab:sampling_setup}).

(iii)~\textit{visual generation (text-to-image)}: DPG-Bench~\citep{hu2024ella}, Diffusion Loss (flow matching loss) on 1K CC12M~\citep{changpinyo2021conceptual} validation samples and FID~\citep{heusel2017gans} and CLIPScore~\citep{hessel2021clipscore} on 30K COCO-Recap~\citep{li2024recaption} validation set, which are closer in length to our training captions (Appx.~\ref{app:prompt-length}).

\subsection{Main Results}
\label{sec:exp_results}
\begin{figure}[!t]
    \centering
    \includegraphics[width=\linewidth]{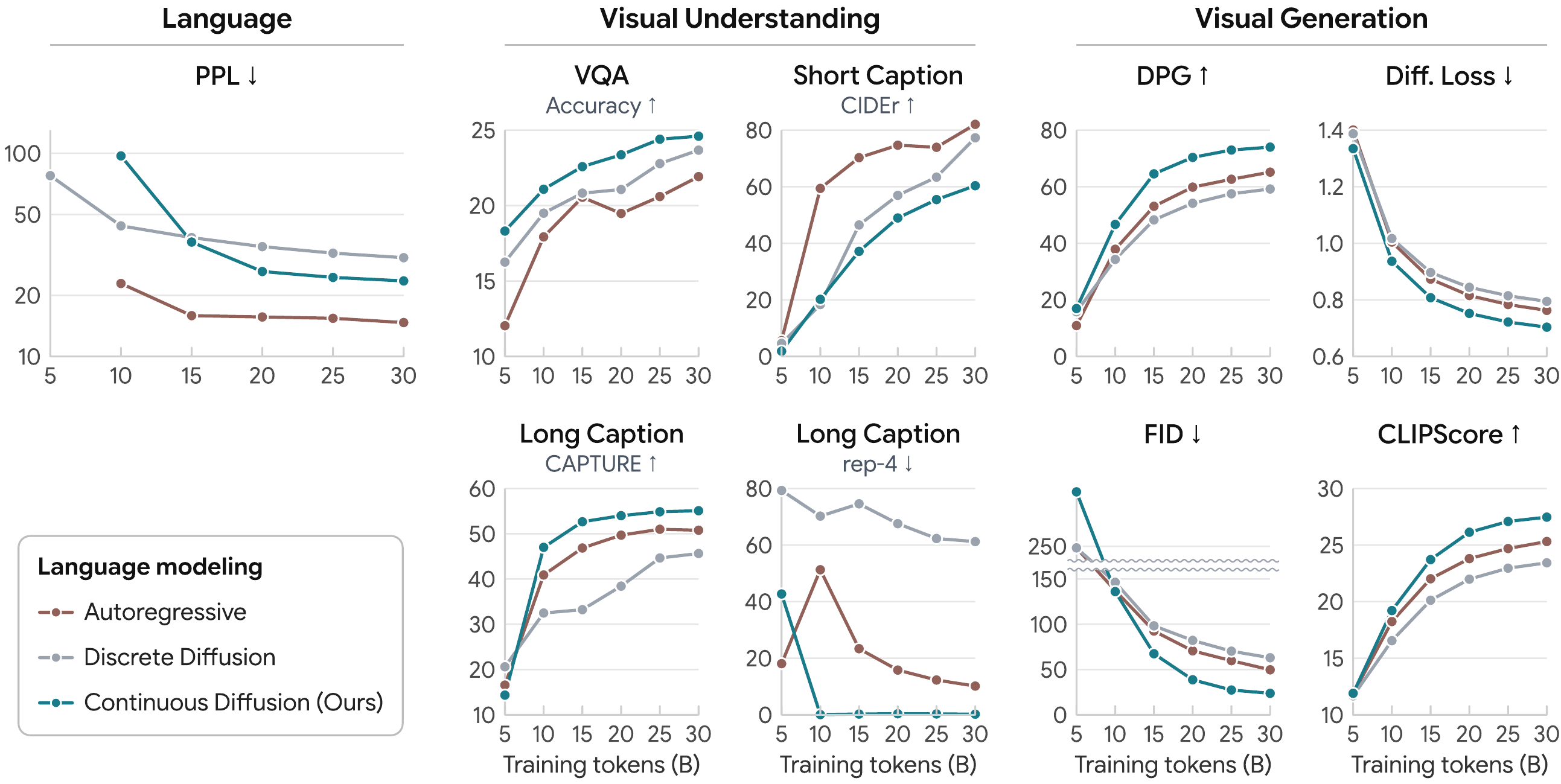}
    \caption{
        \textbf{Training dynamics of UMMs with different language modeling.}
        We compare three language modeling methods for UMMs: Continuous Diffusion (Ours), Discrete Diffusion, Autoregressive.
        All other components, including vision modeling, training data, and backbone architecture are identical (Sec.~\ref{sec:exp_setup}).
    }
    \label{fig:umm_comparison_main}
\end{figure}

Tab.~\ref{tab:umm_main} summarizes multimodal performance at 30B training tokens, with similar trends observed from 10B tokens onward (Fig.~\ref{fig:umm_comparison_main}).
Unified Continuous Diffusion outperforms both baselines on visual generation, average VQA accuracy (particularly on Vision-Centric benchmarks), and long captioning, with substantially less repetition.
These advantages persist even when replacing the T5 Encoder with frozen vocabulary embeddings (Tab.~\ref{tab:umm_main}).
However, autoregressive modeling remains superior on language generation, OCR \& Chart, and short captioning.
We examine these trade-offs in Secs.~\ref{sec:joint_optimization} and~\ref{sec:cd_language}, and further show that the overall trends hold under approximately matched training FLOPs (Appx.~\ref{app:training-flops}).

\FloatBarrier
\begin{table*}[t]
\centering
\setlength{\belowcaptionskip}{6pt}
\caption{\textbf{Multimodal evaluation at 30B training tokens.}
Continuous diffusion leads on visual generation, VQA average, and long captioning, even without the T5 Encoder, while autoregressive modeling leads on language generation, OCR \& Chart, and short captioning.
All models use continuous diffusion for vision, with matched training data and backbones (Sec.~\ref{sec:exp_setup}).
OCR and V-Ctr: OCR \& Chart and Vision-Centric.
w/o T5 Encoder: frozen T5 Vocab Embedding instead (Sec.~\ref{sec:joint_optimization}).
}
\label{tab:umm_main}
\footnotesize
\setlength{\tabcolsep}{3.4pt}
\renewcommand{\arraystretch}{1.1}
\setlength{\dashlinedash}{1.5pt}
\setlength{\dashlinegap}{1.5pt}
\sisetup{detect-weight=true, mode=text}

\newsavebox{\ummMainTopBox}
\begin{lrbox}{\ummMainTopBox}
\begin{tabular}{ll|S[table-format=2.2] *{6}{S[table-format=2.2]} S[table-format=1.4] *{2}{S[table-format=2.2]}}
\toprule
\multicolumn{2}{c|}{\textbf{Generative Modeling}}
& \multicolumn{1}{c}{\textcolor{LangText}{\textbf{Language}}}
& \multicolumn{5}{c}{\textcolor{UndText}{\textbf{Visual Understanding (VQA)}}}
& \multicolumn{4}{c}{\textcolor{GenText}{\textbf{Visual Generation}}} \\
\cmidrule(lr){1-2}\cmidrule(lr){3-3}\cmidrule(lr){4-8}\cmidrule(lr){9-12}
Language & Vision
& {\textcolor{LangText}{PPL\,$\downarrow$}}
& {\textcolor{UndText}{Avg.\,$\uparrow$}}
& {\textcolor{UndText}{Gen.\,$\uparrow$}}
& {\textcolor{UndText}{Know.\,$\uparrow$}}
& {\textcolor{UndText}{OCR\,$\uparrow$}}
& {\textcolor{UndText}{V-Ctr\,$\uparrow$}}
& {\textcolor{GenText}{DPG\,$\uparrow$}}
& {\textcolor{GenText}{Diff.\ loss\,$\downarrow$}}
& {\textcolor{GenText}{FID\,$\downarrow$}}
& {\textcolor{GenText}{CLIPScore\,$\uparrow$}} \\
\midrule
Autoregressive & \multirow{4}{*}{Continuous Diff.} & \bfseries 14.68 & 21.92 & {\underline{23.58}} & 15.92 & \bfseries 27.33 & 20.84 & 65.16 & 0.7628 & 49.72 & 25.31 \\
Discrete Diff. & & 30.63 & 23.67 & 22.97 & \bfseries 29.37 & 13.01 & 29.34 & 59.19 & 0.7947 & 63.02 & 23.43 \\
Continuous Diff. & & 23.54 & \bfseries 24.60 & 23.08 & 26.38 & 14.88 & \bfseries 34.05 & \bfseries 74.00 & {\underline{0.7035}} & \bfseries 23.76 & \bfseries 27.47 \\
\quad\textit{w/o T5 Encoder} & & {\underline{23.50}} & {\underline{23.99}} & \bfseries 23.88 & {\underline{26.42}} & {\underline{15.81}} & {\underline{29.83}} & {\underline{73.17}} & \bfseries 0.6922 & {\underline{24.51}} & {\underline{27.08}} \\
\bottomrule
\end{tabular}
\end{lrbox}

\begin{adjustbox}{max width=\linewidth}
\begin{minipage}{\wd\ummMainTopBox}
\centering
\footnotesize
\usebox{\ummMainTopBox}
\par\vspace{7pt}
\setlength{\tabcolsep}{2.8pt}
\begin{tabular*}{\linewidth}{ll|S[table-format=2.2] @{\hspace{2\tabcolsep}\extracolsep{\fill}} *{2}{S[table-format=2.2]} S[table-format=1.2] *{3}{S[table-format=2.2]} S[table-format=2.2]}
\toprule
\multicolumn{2}{c|}{\textbf{Generative Modeling}}
& \multicolumn{4}{c}{\textcolor{UndText}{\textbf{Visual Understanding (Short Caption)}}}
& \multicolumn{4}{c}{\textcolor{UndText}{\textbf{Visual Understanding (Long Caption)}}} \\
\cmidrule(lr){1-2}\cmidrule(lr){3-6}\cmidrule(lr){7-10}
Language & Vision
& {\textcolor{UndText}{CIDEr\,$\uparrow$}}
& {\textcolor{UndText}{METEOR\,$\uparrow$}}
& {\textcolor{UndText}{CLIPScore\,$\uparrow$}}
& {\textcolor{UndText}{rep-4\,(\%)\,$\downarrow$}}
& {\textcolor{UndText}{CIDEr\,$\uparrow$}}
& {\textcolor{UndText}{METEOR\,$\uparrow$}}
& {\textcolor{UndText}{CAPTURE\,$\uparrow$}}
& {\textcolor{UndText}{rep-4\,(\%)\,$\downarrow$}} \\
\midrule
Autoregressive & \multirow{4}{*}{Continuous Diff.} & \bfseries 82.05 & \bfseries 25.21 & \bfseries 26.30 & 2.00 & 4.03 & 10.79 & 50.78 & 10.16 \\
Discrete Diff. & & {\underline{77.30}} & {\underline{21.47}} & 24.20 & {\underline{0.01}} & 3.26 & 11.16 & 45.64 & 61.22 \\
Continuous Diff. & & 60.35 & 20.81 & 25.20 & \bfseries 0.00 & {\underline{6.10}} & \bfseries 14.58 & {\underline{55.09}} & {\underline{0.24}} \\
\quad\textit{w/o T5 Encoder} & & 46.89 & 17.17 & {\underline{25.43}} & 0.04 & \bfseries 6.36 & {\underline{14.06}} & \bfseries 56.12 & \bfseries 0.11 \\
\bottomrule
\end{tabular*}
\end{minipage}
\end{adjustbox}
\end{table*}

\section{Does Unified Continuous Diffusion Ease Joint Optimization?}
\label{sec:joint_optimization}
Training a single model with modality-specific objectives can suffer from \textit{modality competition}, where learning signals from different modalities interfere with one another~\citep{deng2025emerging}.
By learning the same type of generation path~\citep{lipman2022flow,lipman2024flow} from noise to clean latents across both modalities, Unified Continuous Diffusion may encourage more compatible learning signals on the shared parameters.
We investigate whether this unification reduces modality competition and facilitates joint optimization.

\paragraph{Unified Continuous Diffusion reduces modality competition (Tab.~\ref{tab:modality_competition}).}
We compare how the language and vision objectives interact on the shared transformer parameters $\theta_s$ at 30B training tokens, using \textit{gradient cosine similarity} $S_{\mathrm{inter}} = \cos(\nabla_{\theta_s}\mathcal{L}_{\text{language}}, \nabla_{\theta_s}\mathcal{L}_{\text{vision}})$, \textit{gradient conflict} $c_g = -(S_{\mathrm{inter}} - S_{\mathrm{base}})$~\citep{hao2025unix}, where $S_{\mathrm{base}}$ is a reference similarity, and \textit{inter-task affinity} $A_{a\rightarrow b}$~\citep{fifty2021efficiently}, which measures how much a gradient step on objective $a$ reduces the loss of objective $b$ (see Appx.~\ref{app:modality-competition} for definitions and the measurement protocol).
Unified Continuous Diffusion exhibits the least modality competition across all three metrics (Tab.~\ref{tab:modality_competition}), yielding more aligned gradients and lower gradient conflict than both baselines.
Its inter-task affinities are also positive in both directions, i.e., a gradient step on either objective slightly reduces the loss of the other, and are about 6--7 times those of autoregressive modeling.
These findings suggest that unifying the generative formulation leads to more compatible learning across modalities.

\begin{table}[H]
\centering
{
\setlength{\belowcaptionskip}{6pt}
\caption{\textbf{Gradient-based modality competition analysis.}
Unified Continuous Diffusion shows the least modality competition across all metrics.
Gradient cosine similarity and conflict $c_g$ are measured between the text and image objectives.
Inter-task affinity $A_{a\rightarrow b}$ is the relative loss reduction on objective $b$ after a single SGD update on objective $a$.
See Appx.~\ref{app:modality-competition} for evaluation details.
}
\label{tab:modality_competition}
\fontsize{8.5pt}{10.2pt}\selectfont
\setlength{\tabcolsep}{6pt}
\renewcommand{\arraystretch}{1.1}
\newcommand{\pmci}[1]{{\fontsize{6.5pt}{7.8pt}\selectfont$\pm$#1}}
\newcommand{\toarrow}{\,{\scriptstyle\rightarrow}\,}
\begin{tabular}{ll|cccc}
\toprule
\multicolumn{2}{c|}{\textbf{Generative Modeling}}
& \multicolumn{2}{c}{\textbf{Gradient Conflict}}
& \multicolumn{2}{c}{\textbf{Inter-task Affinity} ($\times 10^{-4}$)} \\
\cmidrule(lr){1-2}
\cmidrule(lr){3-4}
\cmidrule(lr){5-6}
Language & Vision
& Cos.\ Sim.\ $\uparrow$
& Grad. Conflict $c_g$ $\downarrow$
& Image$\toarrow$Text $\uparrow$
& Text$\toarrow$Image $\uparrow$ \\
\midrule
Autoregressive & \multirow{3}{*}{Continuous Diff.} & 0.011\pmci{0.001} & 0.838\pmci{0.006} & 0.579\pmci{0.231} & 0.490\pmci{0.141} \\
Discrete Diff. & & 0.001\pmci{0.001} & 0.478\pmci{0.041} & \textminus0.183\pmci{0.279} & \textminus0.302\pmci{0.143} \\
Continuous Diff. & & \textbf{0.074}\pmci{0.007} & \textbf{0.305}\pmci{0.020} & \textbf{3.448}\pmci{1.008} & \textbf{3.483}\pmci{0.407} \\
\bottomrule
\end{tabular}
}
\end{table}

\begin{figure}[!t]
    \centering
    \makebox[\linewidth][l]{\hspace*{-0.05137\linewidth}\includegraphics[width=1.05311\linewidth,trim=0 0 4.93bp 0,clip]{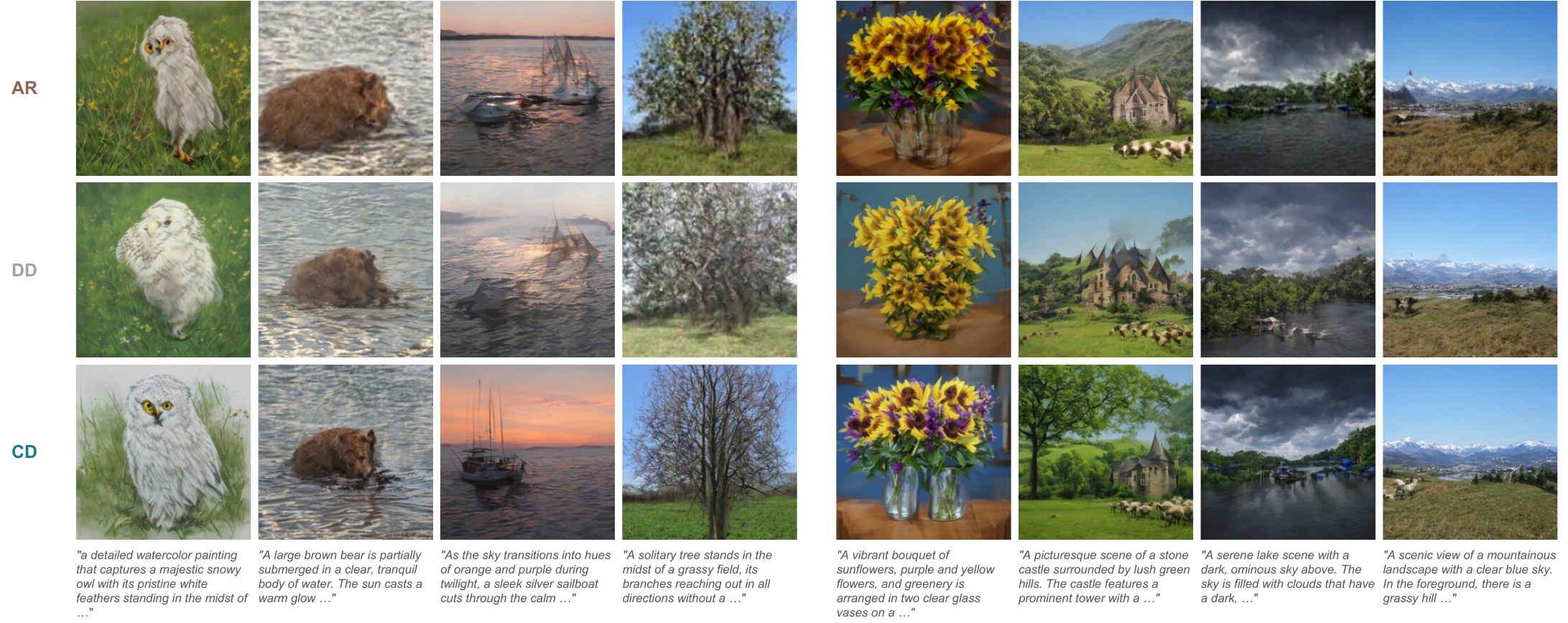}}
    \caption{
\textbf{Qualitative text-to-image generation results on DPG-Bench (left) and COCO-Recap (right).}
We compare UMMs with continuous diffusion (CD), autoregressive (AR),
and discrete diffusion (DD) language modeling, all trained on 30B tokens
and sharing the same continuous diffusion formulation for visual generation.
All images are sampled from the same initial noise with a 64-step Euler solver on a uniform time grid and CFG scale 3.
}
    \label{fig:t2i_qual_main}
\end{figure}

\newpage
\paragraph{Unified Continuous Diffusion achieves the strongest visual generation (Figs.~\ref{fig:umm_comparison_main} and~\ref{fig:t2i_qual_main}, Tab.~\ref{tab:umm_main}).}
Since all three UMMs share the same visual representation, objective, and sampling procedure, differences in visual generation reflect the language modeling trained alongside it.
Unified Continuous Diffusion performs substantially better than both baselines, achieving lower visual diffusion loss throughout training and surpassing the 30B-token autoregressive baseline in DPG with only 20B training tokens.
The three UMMs are ranked in the same order by visual diffusion loss, DPG, and FID as by gradient similarity and inter-task affinity (Tab.~\ref{tab:modality_competition}).
Qualitative comparisons are shown in Fig.~\ref{fig:t2i_qual_main}.

\paragraph{Visual generation gains persist without T5 Encoder (Tab.~\ref{tab:umm_main}).}
One might posit that the strong performance of continuous diffusion is driven by the strong pretrained T5 language encoder, which the autoregressive and discrete diffusion baselines do not have access to. To test this hypothesis, we also train a continuous diffusion model with a simple linear T5 vocab embedding; Tab~\ref{tab:umm_main} show that this variant is nearly identical for visual generation and still outperforms baselines on every metric. Thus, the gains cannot be attributed solely to the strong T5 encoding.

Taken together, these results provide consistent evidence that unifying the generative modeling eases joint optimization.
We acknowledge that establishing causality requires further controlled comparisons, such as loss-weight ablations, which we leave to future work (Sec.~\ref{sec:limitation}).

\section{How Does Continuous Diffusion Language Modeling Behave in Multimodal Tasks?}
\label{sec:cd_language}
Continuous diffusion language models are actively being studied~\citep{yang2026continuous,hu2026elf,dieleman2026continuousdlms}, yet how they behave in multimodal settings remains largely unexplored.
Since the three UMMs differ only in language modeling, we refer to each by its language modeling method in this section.
We first examine how continuous diffusion performs across language and visual understanding tasks (Sec.~\ref{sec:cd_visual_understanding}), then analyze how iterative refinement and inference-time controls shape its generation behavior (Sec.~\ref{sec:cd_inference_behavior}), and finally investigate how the choice of language latent space affects its performance (Sec.~\ref{sec:ablation_language_latent}).

\subsection{Continuous Diffusion Language Modeling across Tasks}
\label{sec:cd_visual_understanding}
\paragraph{Language: Continuous diffusion benefits from iterative denoising (Fig.~\ref{fig:denoising_step_sweep}).}
Autoregressive modeling achieves better generative perplexity than continuous diffusion (Tab.~\ref{tab:umm_main}), consistent with text-only findings under matched training compute~\citep{gulrajani2023likelihood,yang2026continuous}.
However, the PPL of continuous diffusion keeps decreasing with more denoising steps: increasing them from 64 to 128 lowers it from 23.54 to 15.7, close to the 14.68 of autoregressive modeling (Fig.~\ref{fig:denoising_step_sweep}).

\paragraph{VQA: Continuous diffusion achieves higher average scores (Fig.~\ref{fig:umm_comparison_main}, Tab.~\ref{tab:umm_main}).}
On VQA, Unified Continuous Diffusion achieves the highest average score among the three UMMs (24.60 vs.\ 21.92 for AR; Tab.~\ref{tab:umm_main}), and it leads at every training budget (Fig.~\ref{fig:umm_comparison_main}).
It performs comparably to or better than AR in all categories except OCR \& Chart, which we discuss below.
The largest difference appears on Vision-Centric benchmarks, which cover spatial relations, counting, and depth (34.05 vs.\ 20.84 for AR).

\begin{figure}[!h]
\input{figures/long_captioning_qual}
\par\medskip
\input{figures/long_captioning_length_sweep}
\end{figure}

\paragraph{Long Captioning: Continuous diffusion adds details instead of repetition (Figs.~\ref{fig:long_captioning_qual} and~\ref{fig:long_captioning_length_sweep}, Tab.~\ref{tab:umm_main}).}
Continuous diffusion outperforms both baselines on all long captioning metrics with almost no repetition (Tab.~\ref{tab:umm_main}).
In this comparison, however, AR stops at EOS, whereas the diffusion models are given the target length.
We therefore also compare all models at matched caption lengths, where AR generates until the target length without sampling EOS (Fig.~\ref{fig:long_captioning_length_sweep}).
As caption length increases, AR exhibits substantially more repetition without corresponding improvements in caption quality.
In contrast, continuous diffusion continues to improve in both CAPTURE and METEOR while maintaining negligible repetition.
Qualitative examples further illustrate that continuous diffusion adapts the overall sentence structure to accommodate additional details, whereas AR tends to repeat earlier phrases (Fig.~\ref{fig:long_captioning_qual}).

This advantage \emph{cannot be explained by length awareness alone}, as discrete diffusion also receives the target length but exhibits even greater repetition.
AR and discrete diffusion generate text token by token, and a generated token is not updated, whereas continuous diffusion jointly denoises all tokens.
This suggests that joint denoising facilitates global planning, allowing continuous diffusion to use additional generation length for richer visual descriptions rather than repetition.

\paragraph{Short Captioning \& OCR: Continuous diffusion falls behind (Fig.~\ref{fig:umm_comparison_main}, Tab.~\ref{tab:umm_main}).}
Autoregressive modeling outperforms continuous diffusion by a large margin on short captioning and OCR \& Chart (Tab.~\ref{tab:umm_main}).
A similar gap appears in language generation, in line with prior findings that continuous diffusion language models require more training compute than autoregressive models to reach comparable likelihoods~\citep{gulrajani2023likelihood,yang2026continuous}.
One possible explanation is that autoregressive modeling, trained with teacher forcing, learns language priors more efficiently under the same training budget, and such priors may be especially important for tasks that require precise text outputs.
The gap on short captioning, however, narrows as training proceeds, from 39.2 CIDEr points at 10B training tokens to 21.7 at 30B (Fig.~\ref{fig:umm_comparison_main}).

\subsection{Inference-Time Refinement and Control}
\label{sec:cd_inference_behavior}

Unlike autoregressive modeling, continuous diffusion iteratively
refines the entire target sequence and offers explicit control over
the generation process. As in visual diffusion, this iterative process may enable progressive
improvements in generation quality and flexible control over the
generated content. We examine how this refinement evolves during denoising and how
generation behavior varies with the number of denoising steps,
target length, and guidance scale.

\begin{figure}[!h]
\input{figures/length_control}
\end{figure}
\begin{figure}[!t]
\input{figures/attention_denoising}
\par\medskip
\input{figures/denoising_step_sweep}
\end{figure}

\paragraph{Length-controlled generation (Fig.~\ref{fig:length_control}).}
Since the target length is specified before denoising, continuous
diffusion can explicitly control the length of its generated text. As illustrated in Fig.~\ref{fig:length_control}, the model
flexibly adapts its responses to different target lengths,
ranging from concise answers to more detailed descriptions. Rather than simply repeating an existing response, the model
can reorganize the entire response to accommodate the specified
length. Together with our findings on captioning (Sec.~\ref{sec:cd_visual_understanding}), these results highlight the flexibility of jointly generating all target tokens with explicit length awareness.

\paragraph{Progressive refinement through denoising (Figs.~\ref{fig:attention_denoising} and~\ref{fig:denoising_step_sweep}).}
Continuous diffusion progressively refines not only the target text latents but also their interactions with the visual condition.
As illustrated in Fig.~\ref{fig:attention_denoising}, attention from the denoising text tokens to image tokens gradually shifts from broadly distributed regions toward those relevant to answering the question.
For questions involving spatial relations, the model increasingly attends to the entities whose relationships determine the answer.
This iterative refinement is also reflected in generation quality, although its benefits vary across tasks (Fig.~\ref{fig:denoising_step_sweep}).
Language generation benefits substantially from additional denoising steps, with generative perplexity consistently decreasing as the number of steps increases.

\begin{figure}[t]
    \centering
    \includegraphics[width=\linewidth]{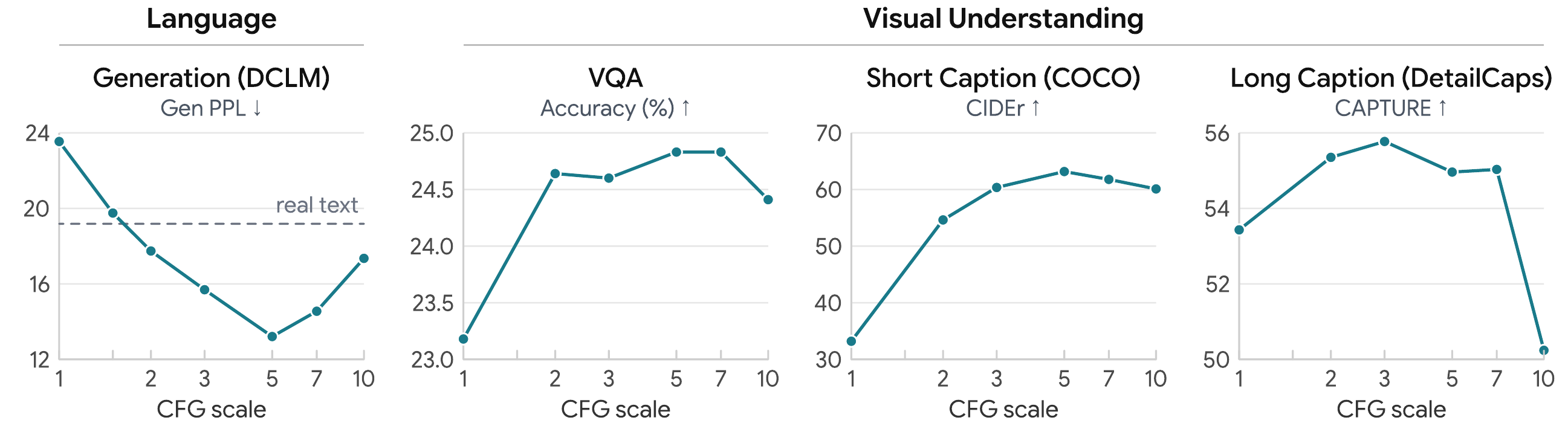}
    \caption{
        \textbf{Effect of classifier-free guidance scale on language and visual understanding.}
        Performance of Unified Continuous Diffusion as a function of the CFG scale
        on language generation (DCLM, Gen PPL) and visual understanding
        (VQA accuracy, COCO CIDEr, DetailCaps CAPTURE).}
    \label{fig:cfg_sweep}
\end{figure}

\paragraph{Classifier-free guidance (Fig.~\ref{fig:cfg_sweep}).}
We further examine how the guidance scale affects generation
quality across tasks (Fig.~\ref{fig:cfg_sweep}).
Both language generation and visual understanding generally
benefit from moderate guidance scales (3--5), whereas excessive
guidance degrades performance.
Although the optimal scale varies across tasks, these results
demonstrate the importance of balancing guidance strength and
generation quality.

\subsection{Ablation on Language Latent Spaces}
\label{sec:ablation_language_latent}

We compare language latent spaces from existing text encoders for continuous diffusion language modeling.
We exclude visual generation to focus on language generation and image-to-text tasks; the effect of the language latent on visual generation is examined in Sec.~\ref{sec:joint_optimization}.

\paragraph{Experimental Setup.}
All variants are trained for 15B tokens\rev{ (see Appx.~\ref{app:latent_ablation} for the experimental setup)}.
We compare four representations: T5 Vocab
Embedding~\citep{raffel2020exploring}, Cola VAE
latents~\citep{guo2026continuous}, T5 Encoder features,
and a vision-aligned SigLIP2 Latent~\citep{tschannen2025siglip}.
We find that reconstructing text from SigLIP2's text encoder features is difficult\rev{: given clean latents, the decoder head reaches approximately 90\% token-level accuracy}, compared to 99\% for the other latents.
Inspired by RAEv2~\citep{singh2026improved}, we define the SigLIP2 Latent as the average of its \rev{separately normalized vocabulary embeddings and last-layer hidden states (before the final LayerNorm)}, which raises \rev{this} accuracy to 99\%.
Results are reported in Tab.~\ref{tab:lang_latent_ablation}.

\begin{table}[!h]
\centering
\setlength{\belowcaptionskip}{6pt}
\caption{\textbf{Language latent space ablation.}
T5 Vocab Embedding performs comparably to T5 Encoder, and vision-aligned SigLIP2 captions well despite weak language generation.
We compare T5 Encoder~\citep{raffel2020exploring} (default), T5 Vocab Embedding, SigLIP2~\citep{tschannen2025siglip}, and Cola VAE~\citep{guo2026continuous} latents, each trained for 15B tokens without visual generation (Sec.~\ref{sec:ablation_language_latent}\rev{; Appx.~\ref{app:latent_ablation}}).
SigLIP2 Latent$^\dagger$ averages the \rev{separately normalized vocabulary embeddings and last-layer hidden states} of the SigLIP2 text encoder.
}
\label{tab:lang_latent_ablation}
\footnotesize
\setlength{\tabcolsep}{2pt}
\renewcommand{\arraystretch}{1.1}
\sisetup{detect-weight=true, mode=text}

\newlength{\langLatentCapW}\newlength{\langLatentVqaW}\newlength{\langLatentTmpW}
\settowidth{\langLatentCapW}{CLIPScore\,$\uparrow$}
\settowidth{\langLatentTmpW}{CAPTURE\,$\uparrow$}
\ifdim\langLatentTmpW>\langLatentCapW \setlength{\langLatentCapW}{\langLatentTmpW}\fi
\settowidth{\langLatentTmpW}{\textbf{Visual Understanding (Short Caption)}}
\ifdim\dimexpr(\langLatentTmpW-6\tabcolsep)/4\relax>\langLatentCapW
  \setlength{\langLatentCapW}{\dimexpr(\langLatentTmpW-6\tabcolsep)/4\relax}\fi
\setlength{\langLatentVqaW}{\dimexpr(8\langLatentCapW+16\tabcolsep)/6-2\tabcolsep\relax}

\begin{adjustbox}{max width=\linewidth}
\begin{tabular}{c@{\hspace{5pt}}|*{6}{S[table-format=2.2, table-column-width=\langLatentVqaW]}}
\toprule
\multirow{2}{*}{\textbf{Language Latent}}
& \multicolumn{1}{c}{\textcolor{LangText}{\textbf{Language}}}
& \multicolumn{5}{c}{\textcolor{UndText}{\textbf{Visual Understanding (VQA)}}} \\
\cmidrule(lr){2-2}\cmidrule(lr){3-7}
& {\textcolor{LangText}{PPL\,$\downarrow$}}
& {\textcolor{UndText}{Avg.\,$\uparrow$}}
& {\textcolor{UndText}{Gen.\,$\uparrow$}}
& {\textcolor{UndText}{Know.\,$\uparrow$}}
& {\textcolor{UndText}{OCR\,$\uparrow$}}
& {\textcolor{UndText}{V-Ctr\,$\uparrow$}} \\
\midrule
T5 Encoder & \bfseries 21.63 & \bfseries 23.72 & \bfseries 23.58 & \bfseries 26.75 & {\underline{13.43}} & {\underline{31.12}} \\
T5 Vocab Embedding & {\underline{25.51}} & {\underline{22.98}} & {\underline{23.47}} & {\underline{26.01}} & \bfseries 14.26 & 28.18 \\
SigLIP2 Latent$^\dagger$ & 55.73 & 20.45 & 19.65 & 25.84 & 4.27 & \bfseries 32.03 \\
Cola VAE &49.83 & 16.71 & 19.89 & 23.88 & 3.79 & 19.27 \\
\bottomrule
\end{tabular}
\end{adjustbox}
\par\vspace{7pt}
\begin{adjustbox}{max width=\linewidth}
\begin{tabular}{c@{\hspace{5pt}}|*{8}{S[table-format=2.2, table-column-width=\langLatentCapW]}}
\toprule
\multirow{2}{*}{\textbf{Language Latent}}
& \multicolumn{4}{c}{\textcolor{UndText}{\textbf{Visual Understanding (Short Caption)}}}
& \multicolumn{4}{c}{\textcolor{UndText}{\textbf{Visual Understanding (Long Caption)}}} \\
\cmidrule(lr){2-5}\cmidrule(lr){6-9}
& {\textcolor{UndText}{CIDEr\,$\uparrow$}}
& {\textcolor{UndText}{METEOR\,$\uparrow$}}
& {\textcolor{UndText}{CLIPScore\,$\uparrow$}}
& {\textcolor{UndText}{rep-4\,(\%)\,$\downarrow$}}
& {\textcolor{UndText}{CIDEr\,$\uparrow$}}
& {\textcolor{UndText}{METEOR\,$\uparrow$}}
& {\textcolor{UndText}{CAPTURE\,$\uparrow$}}
& {\textcolor{UndText}{rep-4\,(\%)\,$\downarrow$}} \\
\midrule
T5 Encoder & 44.32 & 16.85 & {\underline{24.14}} & {\underline{0.01}} & 5.50 & {\underline{14.09}} & 53.16 & 0.37 \\
T5 Vocab Embedding & {\underline{49.07}} & \bfseries 17.99 & \bfseries 25.12 & {\underline{0.01}} & \bfseries 5.74 & 13.67 & \bfseries 55.06 & 0.46 \\
SigLIP2 Latent$^\dagger$ & \bfseries 50.80 & {\underline{17.88}} & 23.07 & \bfseries 0.00 & {\underline{5.69}} & \bfseries 14.24 & {\underline{54.69}} & \bfseries 0.18 \\
Cola VAE &4.46 & 6.20 & 14.59 & \bfseries 0.00 & 1.27 & 10.09 & 40.31 & {\underline{0.24}} \\
\bottomrule
\end{tabular}
\end{adjustbox}
\end{table}

\paragraph{T5 Vocab Embedding remains competitive with T5 Encoder (Tab.~\ref{tab:lang_latent_ablation}).}
As in the UMM comparison (Tab.~\ref{tab:umm_main}), the two T5-based latents perform similarly on average (Tab.~\ref{tab:lang_latent_ablation}).
T5 Encoder is better on PPL and VQA average, while T5 Vocab Embedding scores higher on most captioning metrics.

\paragraph{Vision-aligned SigLIP2 Latent is robust on captioning even with a weak language prior (Tab.~\ref{tab:lang_latent_ablation}).}
SigLIP2 achieves the highest short-caption CIDEr and Vision-Centric VQA scores, while remaining competitive on long captioning.
However, it exhibits the highest generative PPL and substantially lower OCR \& Chart accuracy than the T5-based latents.
These results suggest that vision-aligned language latents can benefit perception-oriented tasks at the expense of language generation quality.

\paragraph{OCR follows language generation quality (Tabs.~\ref{tab:lang_latent_ablation} and~\ref{tab:umm_main}).}
OCR \& Chart accuracy follows PPL both across language latents and across language modeling methods.
Cola VAE and SigLIP2, the two latents with the highest PPL, score below 5, whereas the T5-based latents score above 13 (Tab.~\ref{tab:lang_latent_ablation}); likewise, autoregressive modeling has the lowest PPL and by far the highest score (27.33 vs.\ at most 15.81; Tab.~\ref{tab:umm_main}).
Since OCR \& Chart requires precise text outputs, we hypothesize that it is particularly sensitive to language capability.

\section{Limitations}
\label{sec:limitation}

\paragraph{Limited training and data scale.}
All experiments use a single model scale (a 1.3B-parameter backbone trained on 30B tokens) and a fixed data mixture. Whether the observed trends hold for larger models, longer training, or different data compositions remains an open question for future work.

\paragraph{Limited ablation scope.}
To keep the comparison controlled, we fix several design choices. Each language modeling paradigm is represented by one method: next-token prediction for autoregressive modeling, masked diffusion~\citep{sahoo2024simple} for discrete diffusion, and ELF~\citep{hu2026elf} for continuous diffusion. Other methods within each paradigm, such as block diffusion~\citep{arriola2025block} or other continuous diffusion language models~\citep{li2022diffusion,dieleman2022continuous}, may lead to different trade-offs. In addition, all models share equal loss weights ($\lambda_v = \lambda_l = 1$), but since the language objectives differ in form and scale across paradigms, the same weights may balance the two modalities differently in each UMM. Per-paradigm weight tuning would help isolate the contribution of reduced modality competition to the visual generation gains (Sec.~\ref{sec:joint_optimization}). Finally, all models use a fully dense backbone without modality-specific or expert parameters, such as MoT~\citep{liang2024mixture} or MoE. We leave broader ablations over these choices to future work.

\paragraph{Dependence on a given output token length.}
Since we train without EOS or padding tokens, our model does not decide on its own when to stop: the output length must be given before denoising. This enables length-aware generation (Fig.~\ref{fig:length_control}), but it also makes performance depend on how well the length is chosen. Given a suitable length, the model makes better use of additional denoising steps: when each VQA answer is set to its ground-truth length (Appx.~\ref{app:vqa-gt-length}), the average VQA score rises from about 24.4 to 26.1 as the number of steps grows from 1 to 64 (Fig.~\ref{fig:denoising_step_vqa_gt_length}). Since ground-truth lengths are not available at test time, the model needs a way to choose the length itself, such as predicting it from the input or learning to fill unused positions with EOS tokens~\citep{guo2026continuous,nie2026large}. We leave this to future work.

\section{Conclusion}
In this work, we studied Unified Continuous Diffusion, which models both language and vision through continuous diffusion.
Through controlled pretraining comparisons with autoregressive and discrete diffusion language modeling, we found that unifying the generative formulation improves gradient alignment across modalities, facilitates joint optimization, and yields better visual generation.
We further identified task-dependent trade-offs in continuous diffusion language modeling, which excels in vision-centric understanding and long captioning but remains less effective in language generation, short captioning, and OCR under the same training budget.
In particular, jointly denoising the entire text sequence enables explicit length control and allows the model to incorporate richer visual details as the target length increases, with minimal repetition.
These findings highlight that the choice of language modeling paradigm has implications beyond language generation, shaping both multimodal optimization and visual capabilities.

\bibliographystyle{plainnat}
\bibliography{iclr2027_conference}

\clearpage
\beginappendix
\section{Related Work}
\label{app:related_work}

\paragraph{Unified models with autoregressive language generation.}
Early unified models, including Chameleon~\citep{team2024chameleon},
Emu3~\citep{wang2024emu3}, and Janus~\citep{wu2025janus},
autoregressively generate text and discrete image tokens.
Subsequent approaches retain autoregressive language generation
while adopting different visual generation objectives.
Show-o~\citep{xie2025show} and Emu3.5~\citep{cui2025emu3}
use discrete image diffusion, whereas
Transfusion~\citep{zhou2025transfusion},
JanusFlow~\citep{ma2025janusflow},
Show-o2~\citep{xie2026show}, and
BAGEL~\citep{deng2025emerging}
employ continuous visual diffusion or flow matching.
Other systems, such as SEED-X~\citep{ge2024seed},
BLIP3-o~\citep{chen2025blip3}, and
OmniGen2~\citep{wu2025omnigen2},
connect autoregressive language backbones to separate
diffusion-based visual generators.
Despite differences in visual representations and architectures,
these methods retain autoregressive language generation.

\paragraph{Unified models with diffusion-based language generation.}
UniD3~\citep{hu2022unified},
MMaDA~\citep{yang2026mmada},
Muddit~\citep{shi2025muddit}, and
Omni-Diffusion~\citep{li2026omni}
unify language and image generation through discrete diffusion.
Dual Diffusion~\citep{li2025dual} instead combines discrete
language diffusion with continuous image flow matching,
retaining distinct state spaces across modalities.
Continuous multimodal approaches, including
UniDiffuser~\citep{bao2023one},
MLD~\citep{bounoua2024multi},
OmniFlow~\citep{li2025omniflow}, and
Cola~\citep{guo2026continuous},
model continuous representations of both language and images.
However, these approaches differ in their latent representations,
text decoding mechanisms, and evaluation scope;
some retain autoregressive text decoders, while visual
understanding evaluations are often limited to captioning
or qualitative demonstrations.
Our work investigates Unified Continuous Diffusion
for language and vision, with evaluation spanning both
generation and broad visual understanding tasks.

\paragraph{\revb{Representation autoencoders for diffusion models.}}
\revb{Representation autoencoders (RAEs)~\citep{zheng2026diffusion} replace the VAE of latent diffusion with a frozen pretrained representation encoder (e.g., DINO, SigLIP, or MAE) paired with a trained decoder, so that diffusion operates in a high-dimensional, semantically rich latent space.
With adaptations for high-dimensional latents, such as a dimension-dependent noise schedule shift, RAEs converge faster and generate higher-quality images than VAE-based diffusion models.
RAEv2~\citep{singh2026improved} further improves reconstruction by aggregating multiple encoder layers, and \citet{tong2026scaling} show that these advantages persist in large-scale text-to-image generation.
Since the same latent space also supports visual understanding, a single RAE encoder can serve both tasks in a unified model~\citep{tong2026scaling,tong2026beyond}; we adopt this design for vision (Sec.~\ref{sec:method}).}

\paragraph{Discrete diffusion language models.}
D3PM~\citep{austin2021structured} and subsequent
continuous-time formulations~\citep{campbell2022continuous}
establish categorical diffusion for discrete sequences.
MDLM~\citep{sahoo2024simple} and
\citet{shi2024simplified} simplify masked diffusion
into weighted token prediction, enabling any-order
and parallel generation through iterative unmasking.
Recent models scale this paradigm through
from-scratch pretraining in LLaDA~\citep{nie2026large},
autoregressive adaptation in Dream~\citep{ye2025dream},
and larger-scale training in LLaDA~2.0~\citep{bie2025llada2}.
DiffusionGemma~\citep{team2026diffusiongemma}
further explores efficient blockwise generation.
These methods operate over categorical token states,
unlike continuous diffusion in embedding or latent spaces.

\paragraph{Continuous diffusion language models.}
Early approaches denoise token embeddings, including
Diffusion-LM~\citep{li2022diffusion},
DiffuSeq~\citep{gong2022diffuseq}, and
CDCD~\citep{dieleman2022continuous},
while SSD-LM~\citep{han2023ssd} and
TESS~\citep{mahabadi2024tess} employ
vocabulary-aligned simplex representations.
Latent-space approaches instead model learned
continuous representations:
LD4LG~\citep{lovelace2023latent} uses pretrained
encoder--decoder latents, while
PLANNER~\citep{zhang2023planner} and
Cola~\citep{guo2026continuous}
combine latent diffusion or flow matching with
autoregressive or conditional text decoding.
ELF~\citep{hu2026elf} applies flow matching to
contextual embeddings, jointly refining all target
positions before token decoding.
These approaches highlight how representation
design and decoding mechanisms shape continuous
language generation, particularly the distinction
between latent-space refinement and final token decoding.

\section{Language modeling: Embedded Language Flows}
\label{app:elf}
\rev{Training hyperparameters are listed in Appx.~\ref{app:train_hparams}.}

\subsection{ELF Framework}
\label{app:elf-framework}

\paragraph{Shared-weight denoising and decoding.}
Given a token sequence $\mathbf{s}$ and its encoder latents $\mathbf{x} = E(\mathbf{s})$, the forward process constructs noisy latents via linear interpolation: $\mathbf{z}_t = t\,\mathbf{x} + (1-t)\,\boldsymbol{\epsilon}$, where \rev{$\boldsymbol{\epsilon} \sim \mathcal{N}(\mathbf{0}, s^2\mathbf{I})$ with a noise scale $s$} and $t \in [0,1]$. \rev{Following ELF, text latents are divided by a constant before noising, and $t$ is drawn from a logit-normal distribution.} The denoiser is trained with the $x$-prediction objective $\mathcal{L}_{\mathrm{flow}}$ (Eq.~\ref{eq:flow_matching}).

Concretely, the decoder reuses the denoising Transformer backbone,
augmented with a vocabulary projection head that produces token logits
$\boldsymbol{\ell}_\theta^{\mathrm{dec}}$.
To ensure robustness to imperfect latents at generation time,
the decoder is trained on token-wise corrupted latents
$\tilde{\mathbf{z}}$:
\begin{equation}
  \label{eq:elf-decoding-loss}
  \mathcal{L}_{\mathrm{CE}}
  \;=\;
  \mathbb{E}_{\mathbf{s},\,\tilde{\mathbf{z}}}
  \!\left[\,
    \mathrm{CE}\!\left(
      \boldsymbol{\ell}_\theta^{\mathrm{dec}}(\tilde{\mathbf{z}}),\;
      \mathbf{s}
    \right)
  \right].
\end{equation}
\rev{Following ELF, each token is corrupted with its own level $\tau$, $\tilde{\mathbf{z}} = \tau\,\mathbf{x} + (1-\tau)\,\boldsymbol{\epsilon}$, where $\tau$ is drawn from a logit-normal distribution and $\boldsymbol{\epsilon}$ uses a separate noise scale.}
During decoding, the model operates at $t{=}1$ without self-conditioning.

\begin{revblock}
\paragraph{Training objective.}
\revb{Each training sample is used for decoding with a fixed probability (the decoding-mode probability) and for denoising otherwise.
Decoding samples are trained with $\mathcal{L}_{\mathrm{CE}}$ (Eq.~\ref{eq:elf-decoding-loss}) on all their target spans, and denoising samples with $\mathcal{L}_{\text{flow}}$ using the target in Eq.~\ref{eq:elf-self-conditioning-target}.
The language loss is $\mathcal{L}_{\text{language}} = \mathcal{L}_{\text{flow}} + \mathcal{L}_{\mathrm{CE}}$, where each term is averaged over the target tokens of each sample and then over samples.}
\end{revblock}

\paragraph{Control signals and sampling.}
The model is conditioned on the diffusion timestep~$t$, the self-conditioning CFG scale~$\omega_{\mathrm{sc}}$,
and a binary mode flag $m \in \{\texttt{denoise},\,\texttt{decode}\}$. Whereas ELF~\citep{hu2026elf} encodes these as three control tokens prepended to the input sequence, for simplicity our implementation does not prepend any tokens; instead, the embedded control signals are injected through residual conditioning, i.e., added to the hidden representations of the latent tokens. Only the final denoised latent is passed to the decoder, which produces the output token sequence via position-wise argmax.

\subsection{Self-Conditioning and Classifier-Free Guidance}
\label{app:elf-guidance}

\paragraph{Self-conditioning and training-time self-condition CFG.}
Self-conditioning~\citep{chen2022analog} concatenates a clean-latent estimate~$\mathbf{h}$ with the noisy latent~$\mathbf{z}_t$ along the feature dimension, followed by a learned linear projection. During training, $\mathbf{h}$ is stochastically set to either $\operatorname{sg}(\hat{\mathbf{x}}_\theta^{0})$, a preliminary prediction without self-conditioning, or $\mathbf{0}$, where $\operatorname{sg}$ denotes stop-gradient. Let $\hat{\mathbf{x}}_\theta^{\mathrm{sc}}$ denote the subsequent self-conditioned prediction. For a sampled guidance scale $\omega_{\mathrm{sc}}>0$, ELF replaces the clean target in the denoising objective with
\begin{equation}
  \label{eq:elf-self-conditioning-target}
  \mathbf{x}_{\mathrm{tgt}}
  \;=\;
  \operatorname{sg}\!\left[\,
    \mathbf{x}
    + \left(1 - \tfrac{1}{\omega_{\mathrm{sc}}}\right)
    \!\left(
      \hat{\mathbf{x}}_\theta^{\mathrm{sc}}
      - \hat{\mathbf{x}}_\theta^{0}
    \right)
  \right].
\end{equation}
Setting $\omega_{\mathrm{sc}}{=}1$ recovers standard self-conditioned training. Since guidance is learned during training, inference requires only a single denoiser evaluation per Euler step, where $\mathbf{h}$ is initialized to zero and reuses the previous step's prediction thereafter.

\paragraph{External-condition CFG.}
External condition provides a complementary guidance signal. Let $\hat{\mathbf{x}}_\theta^{\mathrm{cond}}$ and $\hat{\mathbf{x}}_\theta^{\mathrm{drop}}$ denote predictions with full and selectively dropped conditions, respectively. External-condition CFG computes
\begin{equation}
  \label{eq:elf-condition-guidance}
  \hat{\mathbf{x}}_\theta^{\mathrm{cfg}}
  \;=\;
  \hat{\mathbf{x}}_\theta^{\mathrm{drop}}
  + \omega_{\mathrm{cfg}}
  \!\left(
    \hat{\mathbf{x}}_\theta^{\mathrm{cond}}
    - \hat{\mathbf{x}}_\theta^{\mathrm{drop}}
  \right)
\end{equation}
and substitutes this into the velocity computation, requiring two forward passes per step. In our multimodal setting, the condition $\mathbf{c}{=}(\mathbf{c}_{\mathrm{v}},\mathbf{c}_{\mathrm{l}})$ comprises visual and language components. Dropping one component while retaining the other enables modality-specific guidance.

\section{Experimental Details}
\label{app:exp_details}
All models are trained on NVIDIA H100 GPUs, and all evaluations are run on NVIDIA RTX A6000 GPUs.

\subsection{Architecture Details}
\label{app:exp_arch}
\paragraph{Shared backbone.}
All models use the Qwen2.5-1.5B
architecture~\citep{qwen2025qwen2}: 28 layers, hidden width $H=1536$, FFN width 8960 with SiLU, and GQA with 12 query and 2 key--value heads. The backbone is trained from scratch with
$\mathcal{N}(0,0.02^2)$ weight initialization, zero biases,
and untied input/output embeddings.

\paragraph{Vision modeling.}
Both paths use a frozen SigLIP~2 So400m encoder~\citep{tschannen2025siglip} at $224\times224$
(27 blocks and the final LayerNorm, without attention pooling),
producing 256 tokens of dimension 1152.
For generation, the features serve as RAE latents without additional normalization or rescaling. Both paths add fixed 2D sin--cos embeddings after input projection; each image occupies a single RoPE position shared by its 256 tokens.

\paragraph{Text modeling.}
AR and discrete diffusion use the Qwen2.5 tokenizer and token embeddings.
AR minimizes next-token cross-entropy, whereas discrete diffusion applies
absorbing-state masking, leaving condition text unmasked. Discrete diffusion receives no timestep input and uses the SUBS parameterization~\citep{sahoo2024simple}. Unified Continuous Diffusion uses the T5-base tokenizer \rev{(32k vocabulary)} and independently encodes each span with a frozen T5-base encoder into 768-dimensional latents. The self-conditioning concatenation $[\mathbf{z}_t,\mathbf{h}]$ (Appx.~\ref{app:elf-guidance}) is projected through three linear layers. The denoising head comprises RMSNorm and a zero-initialized linear layer ($H\rightarrow768$).
Each text latent slot additionally receives
$\mathrm{Linear}_{3H\rightarrow H}([\mathbf{e}_t,\mathbf{e}_{\omega},\mathbf{e}_m])$,
without adding sequence positions:
$\mathbf{e}_t$ is the mean of four learned vectors plus a timestep embedding, $\mathbf{e}_{\omega}$ encodes the self-conditioning CFG scale $\omega_{\mathrm{sc}}$, and $\mathbf{e}_m$ identifies conditions.

\paragraph{Parameter counts.}
Unified Continuous Diffusion has fewer total and trainable parameters than the autoregressive and discrete diffusion baselines (Tab.~\ref{tab:param_count}).

\begin{table}[H]
\centering
{
\setlength{\belowcaptionskip}{6pt}
\caption{\textbf{Parameter counts of each model.} All models use the same shared backbone and vision modules, with differences arising from their language modeling components.
}
\label{tab:param_count}
\small
\setlength{\tabcolsep}{5pt}
\renewcommand{\arraystretch}{1.1}
\begin{adjustbox}{max width=\linewidth}
\begin{tabular}{c|ccccccc}
\toprule
\multirow{2}{*}{\textbf{Language Modeling}}
& \multicolumn{3}{c}{\textbf{Trainable Modules}}
& \multicolumn{2}{c}{\textbf{Frozen Modules}}
& \multirow{2}{*}{\textbf{Total}}
& \multirow{2}{*}{\textbf{Trainable}} \\
\cmidrule(lr){2-4}
\cmidrule(lr){5-6}
& \shortstack{Shared\\Backbone}
& \shortstack{Qwen Vocab Emb.\\\& LM Head}
& \shortstack{Additional\\Modules}
& \shortstack{T5\\Encoder}
& \shortstack{Vision Enc.\\\& Dec.}
& & \\
\midrule
Autoregressive & 1,321.6M & 465.9M & 0.0M & -- & 1,240.5M & 3.03B & 1.79B \\
Discrete Diff. & 1,321.6M & 465.9M & 0.0M & -- & 1,240.5M & 3.03B & 1.79B \\
Continuous Diff. & 1,321.6M & -- & 41.1M & 109.6M & 1,240.5M & 2.71B & 1.36B \\
\bottomrule
\end{tabular}
\end{adjustbox}
}
\end{table}

\paragraph{Tokenizer and raw-text coverage.}
In our experiments, AR and discrete diffusion use the Qwen2.5 tokenizer, whereas Unified Continuous Diffusion uses the T5-base tokenizer of its T5 Encoder. Since T5 needs more tokens than Qwen2.5 to encode the same text, the matched training-token budget of our experiments covers about 7--14\% less raw text for Unified Continuous Diffusion than for the AR and discrete diffusion baselines, depending on the data source (Tab.~\ref{tab:token_ratio}).

\begin{table}[H]
\centering
{
\setlength{\belowcaptionskip}{6pt}
\caption{\textbf{Raw-text coverage of the T5 tokenizer relative to Qwen2.5.} Raw text covered by the same number of tokens with the T5 tokenizer (Unified Continuous Diffusion), relative to the Qwen2.5 tokenizer (AR and discrete diffusion). This equals the number of Qwen2.5 tokens divided by the number of T5 tokens on identical text, computed on 100K, 160K, and 62.5K randomly sampled examples from DCLM, DCVLM, and i1, respectively. T: text-only, I2T: image-to-text, T2I: text-to-image.}
\label{tab:token_ratio}
\small
\setlength{\tabcolsep}{8pt}
\renewcommand{\arraystretch}{1.1}
\begin{tabular}{c|ccc}
\toprule
& DCLM (T) & DCVLM (I2T) & i1 (T2I) \\
\midrule
Raw text per token budget (T5\,/\,Qwen2.5) & 92.7\% & 93.5\% & 86.1\% \\
\bottomrule
\end{tabular}
}
\end{table}

\subsection{Training Data}
\label{app:exp_train_data}

\paragraph{Language: DCLM.}
We use DCLM-Baseline~\citep{li2024datacomp}, a quality-filtered
English web-text corpus derived from Common Crawl. Our training set consists of 25 of the 100 shards in our \texttt{DCLM-baseline-100BT} snapshot, comprising approximately 25.6M documents. The corresponding corpus size is approximately 25B tokens, estimated from text bytes rather than an exact token count under each model's tokenizer.

\paragraph{Visual understanding: DCVLM.}
We use a training snapshot of the balanced DCVLM collection~\citep{farina2026datacomp}, containing 5,656 shards and approximately 56.2M samples, with a nominal size of 100B multimodal tokens. DCVLM aggregates 160 source datasets spanning image-caption pairs, multimodal documents, text-only data,
and multimodal instruction data. The upstream balanced mixture assigns 40\% of training samples to image captioning, 40\% to visual instruction, 15\% to text-only instruction, and 5\% to  interleaved multimodal documents.

\paragraph{Visual generation: i1.}

We construct a 10M-image training set using the image sources and
synthetic captions released by i1~\citep{zeng2026i1}.
Specifically, we select 1M images from each of ten sources: five real-image datasets (ImageNet-22K~\citep{deng2009imagenet}, YFCC100M~\citep{thomee2016yfcc100m}, RedCaps~\citep{desai2021redcaps}, Places365-Challenge 2016~\citep{zhou2017places}, and Pexels~\citep{Narugo2024PexelsTaggerV0}),
three synthetic-image datasets
(FLUX-Reason-6M~\citep{fang2026flux}, GPT-Image-Edit-1.5M~\citep{wang2025gpt}, and Midjourney v6~\citep{CortexLM2024MidjourneyV6}),
and two text-rendering datasets
(RenderedText~\citep{Wendler2024RenderedText} and TextAtlas~\citep{wang2025textatlas5m}).

\begin{revblock}
\subsection{Training Hyperparameters}
\label{app:train_hparams}
\end{revblock}

\paragraph{\revb{Timestep sampling.}}
\revb{We use the timestep shift of SD3~\citep{esser2024scaling}, written for $t{=}0$ noise and $t{=}1$ data:
\begin{equation}
    S_\alpha(u) = \frac{u}{u + \alpha(1-u)},
\label{eq:time_shift}
\end{equation}
which moves $t$ toward noise for $\alpha>1$.
During training, $t=S_\alpha(u)$ with $\operatorname{logit}u\sim\mathcal{N}(0,\sigma^2)$ ($\sigma$ and $\alpha$ in Tab.~\ref{tab:train_hparams}), drawn once per image and once per target text span; condition latents stay clean ($t{=}1$).
For language, this is identical to ELF's $\operatorname{logit}t\sim\mathcal{N}(-1.5,\,0.8^2)$.}

\begin{table}[H]
\centering
\begin{revblock}
\setlength{\belowcaptionskip}{6pt}
\caption{\textbf{Training hyperparameters of Unified Continuous Diffusion.}
Diffusion settings of the language (ELF) and vision components; optimization settings are given in Sec.~\ref{sec:exp_setup}.
The vision time shift follows the dimension-dependent rule of RAE~\citep{zheng2026diffusion}.}
\label{tab:train_hparams}
\small
\setlength{\tabcolsep}{6pt}
\renewcommand{\arraystretch}{1.1}
\begin{tabular}{llc}
\toprule
& \textbf{Hyperparameter} & \textbf{Value} \\
\midrule
\multirow{10}{*}{Language}
& Latent scaling (divisor) & 0.2 \\
& Noise scale $s$ (denoising) & 2 \\
& \revb{Base std $\sigma$ of $\operatorname{logit}u$} & \revb{0.8} \\
& Time shift $\alpha$ \revb{(Eq.~\ref{eq:time_shift})} & $e^{1.5}\approx4.48$ \\
& Decoding-mode probability (per \revb{sample}) & 0.15 \\
& Decoder corruption level $\tau$ & $\operatorname{logit}(\tau)\sim\mathcal{N}(0.8,\,0.8^2)$ \\
& Noise scale $s$ (decoding) & 5 \\
& Self-conditioning probability & 0.5 \\
& Self-conditioning CFG scale $\omega_{\mathrm{sc}}$ & $[0.5,\,5]$ \\
& Loss weights $\mathcal{L}_{\text{flow}} : \mathcal{L}_{\mathrm{CE}}$ & $1:1$ \\
\midrule
\multirow{2}{*}{Vision}
& \revb{Base std $\sigma$ of $\operatorname{logit}u$} & \revb{1} \\
& Time shift $\alpha$ \revb{(Eq.~\ref{eq:time_shift})} & $\sqrt{256\cdot1152/4096}\approx8.49$ \\
\bottomrule
\end{tabular}
\end{revblock}
\end{table}

\subsection{Evaluation}
\label{app:eval}

\paragraph{Language.}
We evaluate language generation with prefix-conditioned generative perplexity on 100 held-out
DCLM documents. They are drawn from a shard of DCLM-100BT~\citep{li2024datacomp} that is not part of
the 25B-token training subset, keeping the first 100 documents (in file order) that contain at
least 512 tokens under both the Qwen2.5 and T5 tokenizers.
Each document contributes one 512-token chunk taken from its start, tokenized with the model's own
tokenizer (Qwen2.5 for AR and discrete diffusion, T5 for Unified Continuous Diffusion), matching the training chunk length and
document-chunk packing. A condition fraction $f\sim\mathcal{U}(0.1,0.9)$, matching its training range,
is drawn once per document and shared by all models. AR and discrete diffusion sample with temperature 1 and top-$k=50$. Unified Continuous Diffusion uses the settings in Tab.~\ref{tab:sampling_setup}. Generations are scored by GPT-2 Large~\citep{radford2019language}.

\paragraph{Visual understanding.}
We evaluate pretrained checkpoints without instruction tuning on 16 benchmark configurations using VLMEvalKit~\citep{duan2024vlmevalkit} (v0.2rc1).
Following \citet{han2026towards}, we group the benchmarks into four categories:
\emph{General} (GQA~\citep{hudson2019gqa}, MME~\citep{fu2026mme}, MMBench~\citep{liu2024mmbench}, SEED-Bench~\citep{li2023seed}),
\emph{Knowledge} (ScienceQA~\citep{lu2022learn}, MMMU~\citep{yue2024mmmu}, AI2D~\citep{kembhavi2016diagram}, MathVista~\citep{lu2024mathvista}),
\emph{OCR \& Chart} (TextVQA~\citep{singh2019towards}, ChartQA~\citep{masry2022chartqa}, DocVQA~\citep{mathew2021docvqa}, OCRBench~\citep{liu2024ocrbench}),
and \emph{Vision-Centric} (RealWorldQA, MMVP~\citep{tong2024eyes}, CV-Bench 2D/3D~\citep{tong2024cambrian}).
\rev{We report each category score and their mean (Avg.).}

All images are resized bicubically to a 224-pixel long side while preserving aspect ratio, then centered on a black $224\times224$ canvas, consistent with training. Interleaved images retain their original order.
We use VLMEvalKit's prompt templates without modification, system prompts, or role tags. Multiple-choice prompts include answer options and request the correct choice; open-ended VQA prompts append ``Answer the question using a single word or phrase.''; and yes/no prompts remain unchanged.
Evaluation uses VLMEvalKit's local, rule-based scorers without an LLM judge.

Each model follows its respective decoding procedure.
Autoregressive (AR) models use greedy decoding with a 32-token budget.
Discrete diffusion initializes an answer slot with $L$ mask tokens and unmasks the most confident position at each step, requiring $L$ steps without re-masking.
Unified Continuous Diffusion uses the settings in Tab.~\ref{tab:sampling_setup}.
All models use the same prompts:
``Describe this image in one sentence.'' for short captioning
and ``Write a detailed description of the given image.'' for long captioning\rev{,
except that AR additionally receives a length instruction for long captioning in the main comparison (Appx.~\ref{app:ar-length-instruction})}.

\paragraph{Visual generation.}
All models generate $224\times224$ images from Gaussian noise using a 32-step Euler solver on a uniform time grid, without an inference-time timestep shift.
We apply classifier-free guidance (CFG) with scale 3.0, using only image latents as the unconditional input, consistent with caption-dropped training samples.
We use a global random seed of 42 to ensure identical initial noise across models.

\emph{DPG-Bench.}
We evaluate compositional prompt following on DPG-Bench~\citep{hu2024ella} using the i1 evaluation suite~\citep{zeng2026i1}.
The benchmark contains 1,065 dense prompts decomposed into 14,392 questions.
We generate four images per prompt and evaluate each question using mPLUG-large VQA, assigning zero scores to questions whose parent question is answered incorrectly.
The final score is averaged over questions, images, and prompts.

\emph{Diffusion Loss.}
We measure the flow-matching training objective without guidance on 1,000 image--text pairs randomly sampled from CC12M~\citep{changpinyo2021conceptual} with seed 42.
Images are center-cropped and resized to $224\times224$, matching the training preprocessing.
Each pair is evaluated at 10 uniformly spaced timesteps, $u_k=(k+0.5)/10$ for $k=0,\ldots,9$, transformed using the training timestep shift.
We use fixed noise for each image--text pair and timestep, shared across all models.

\emph{FID and CLIPScore.}
We evaluate image quality and image--text alignment on COCO-30K~\citep{lin2014microsoft}, using the first 30,000 sorted image IDs from COCO 2014 validation.
For each image, we select the caption with the lowest annotation ID and generate one image.
FID is computed using \texttt{torch-fidelity} (Inception-v3 pool features) against the corresponding real images, which are center-cropped to square and resized to $224\times224$ using Lanczos interpolation.
CLIPScore is computed using OpenCLIP ViT-L/14.

\begin{table}[H]
\centering
\begingroup
\setlength{\belowcaptionskip}{6pt}
\caption{\textbf{Inference settings of Unified Continuous Diffusion.}
Sampling configurations used for each task in our evaluation (Appx.~\ref{app:eval}). \revb{Time shift $\alpha$ as in Eq.~\ref{eq:time_shift}.}
SC-CFG denotes the self-conditioning CFG scale $\omega_{\mathrm{sc}}$ (Appx.~\ref{app:elf-guidance}), which is applied only to language evaluation.
}
\label{tab:sampling_setup}
\footnotesize
\setlength{\tabcolsep}{3pt}
\renewcommand{\arraystretch}{1.15}
\setlength{\dashlinedash}{1.5pt}
\setlength{\dashlinegap}{1.5pt}
\newcommand{\taskdash}{\noalign{\vskip 2pt}\hdashline\noalign{\vskip 2pt}}
\begin{tabular*}{\linewidth}{@{\extracolsep{\fill}}lcccccclr@{}}
\toprule
\multirow{2}{*}{\textbf{Task}}
& \multirow{2}{*}{\textbf{Sampler}}
& \multirow{2}{*}{\textbf{\begin{tabular}[c]{@{}c@{}}Denoising\\steps\end{tabular}}}
& \multicolumn{2}{c}{\textbf{Time shift $\boldsymbol{\alpha}$}}
& \multicolumn{2}{c}{\textbf{Guidance scale}}
& \multicolumn{2}{c}{\textbf{Target text length}} \\
\cmidrule(lr){4-5}\cmidrule(lr){6-7}\cmidrule(l){8-9}
& & & Train & Eval & CFG & SC-CFG & Benchmark & Tokens \\
\midrule
\textcolor{LangText}{\textbf{Language}}
  & SDE & 64 & 4.48 & 4.48 & 1.0 & 3.0 & \multicolumn{2}{r}{$512 - {}$prefix length} \\
\taskdash
\multirow{5}{*}{\textcolor{UndText}{\textbf{\begin{tabular}[c]{@{}l@{}}Visual\\Understanding\end{tabular}}}}
  & \multirow{5}{*}{ODE} & \multirow{5}{*}{32} & \multirow{5}{*}{4.48} & \multirow{5}{*}{4.48} & \multirow{5}{*}{3.0} & \multirow{5}{*}{1.0}
  & VQA & 1 \\
  & & & & & & & VQA (OCRBench) & 32 \\
  & & & & & & & Short caption (COCO) & 13 \\
  & & & & & & & Long caption (DOCCI) & 144 \\
  & & & & & & & Long caption (DetailCaps) & 217 \\
\taskdash
\textcolor{GenText}{\textbf{\begin{tabular}[c]{@{}l@{}}Visual\\Generation\end{tabular}}}
  & ODE & 32 & 8.49 & 1.00 & 3.0 & -- & \multicolumn{2}{c}{--} \\
\bottomrule
\end{tabular*}
\endgroup
\end{table}

\subsection{Language Latent Ablation}
\label{app:latent_ablation}
\paragraph{\rev{Training and evaluation setup.}}
These models are trained without visual generation data.
DCVLM (a 50B-token subset) and DCLM are sampled 1:1\rev{, with each batch comprising 0.25M tokens}.
Images are aspect-preserving padded to $256\times256$ and encoded by SigLIP2 So400m/16 (256 tokens per image).
DCLM documents are chunked into at most 1,024 tokens, and the condition fraction is drawn from $\mathcal{U}(0.1,0.5)$ with at least 64 condition and target tokens.
All models are trained for 15B tokens ($\approx$59.7k steps); the backbone and optimizer follow Sec.~\ref{sec:exp_setup}.
\rev{The decoding-mode probability is 0.2.}
The decoder head predicts over each encoder's own tokenizer vocabulary.
\rev{The Gemma and Cola tokenizers encode the same text with about 10--15\% fewer tokens than the T5 tokenizer, so the same token budget covers more raw text for SigLIP2 and Cola VAE.}
\rev{Evaluation follows the main setting (Appx.~\ref{app:eval}).}

\begin{itemize}
\item \textbf{SigLIP2 Latent:} $\tfrac12[\mathrm{LN}(e_w)+\mathrm{LN}(h_{12})]$, where $e_w$ is the token embedding without positions, $h_{12}$ is the last-layer hidden state before the final LayerNorm, and LN has no affine parameters. SigLIP2-B text encoder, Gemma tokenizer (256k). Texts are encoded in independent 64-token windows (SigLIP2's position limit). $d{=}768$.
\item \textbf{\rev{Cola VAE}:} posterior mean of the released \rev{Cola DLM} text-VAE encoder (4 layers, causal attention), followed by its non-affine LayerNorm. \rev{Cola tokenizer (100k).} $d{=}16$.
\end{itemize}

\section{Joint Optimization and Visual Generation}
\label{app:joint_optimization}

\subsection{Gradient-based Modality Competition Analysis}
\label{app:modality-competition}
We analyze text--image modality competition using Gradient Conflict and Inter-task Affinity in Tab.~\ref{tab:modality_competition}.

\paragraph{Setup.}
All models are evaluated at their 30B-token EMA checkpoints. Both metrics are computed on the same 32 batches. Each batch contains 256 text-only (DCLM), 256 image-to-text (DCVLM), and 256 text-to-image (i1) samples. For each metric, we report the mean over the 32 batches with its 95\% bootstrap confidence interval.

\paragraph{Gradient Conflict.}
Following Uni-X~\citep{hao2025unix}, we measure gradient conflict between two objectives on the shared Transformer parameters $\theta_s$: $\mathcal{L}_{\mathrm{text}}$ (text-only and image-to-text losses) and $\mathcal{L}_{\mathrm{image}}$ (text-to-image loss). We compute the cosine similarity between their gradients, $S_{\mathrm{inter}}$, and compare it against a reference similarity, $S_{\mathrm{base}}$, obtained from two joint-objective gradients computed on disjoint half-batches (128 samples per source in each half). The conflict score is defined as
\begin{equation}
  c_g = - (S_{\mathrm{inter}} - S_{\mathrm{base}}).
  \label{eq:grad-conflict}
\end{equation}
Lower $c_g$ indicates less inter-task gradient conflict relative to the reference. All similarities use flattened, concatenated, unclipped gradients of the shared Transformer parameters, averaged over 32 batches.

\paragraph{Inter-task Affinity.}
Following TAG~\citep{fifty2021efficiently}, we measure how a gradient update for one objective affects the loss of the other. For each objective $a \in \{\mathrm{text}, \mathrm{image}\}$, we perform a single virtual SGD step with learning rate $\eta = 0.05$. Gradients are computed over all trainable parameters, globally clipped to norm 1, and applied only to the shared Transformer parameters, keeping all other parameters fixed. Let $\theta$ denote all trainable parameters and $\theta^{(a)}$ the parameters after this update. The affinity from objective $a$ to the other objective $b$ is
\begin{equation}
  A_{a \rightarrow b} = 1 - \frac{\mathcal{L}_b(\theta^{(a)})}{\mathcal{L}_b(\theta)}, \qquad a \neq b.
  \label{eq:inter-task-affinity}
\end{equation}
Positive affinity indicates that the update reduces the receiver's loss, while negative affinity indicates interference. Each virtual update starts independently from the 30B-token EMA checkpoint.

\subsection{Prompt Length Generalization in Visual Generation}
\label{app:prompt-length}

Our visual generation training data (i1) contains substantially longer and more detailed captions than the original COCO prompts commonly used for FID and CLIPScore. To examine how this length mismatch affects evaluation, we compare FID and CLIPScore on the original COCO captions and on COCO-Recap~\citep{li2024recaption}, whose captions are closer in length to our training captions.

\paragraph{Caption length distributions.}
The original COCO prompts are an order of magnitude shorter than the i1 training captions and lie far below even the 10th percentile of the training length distribution, whereas COCO-Recap captions are much closer to it (Tab.~\ref{tab:caption-length}).

\begin{table}[H]
\centering
{
\caption{\textbf{Prompting caption length distributions measured with the T5 tokenizer.} Values are median [P10--P90].}
\label{tab:caption-length}
\small
\begin{tabular}{lccc}
\toprule
 & i1 Training & COCO & COCO-Recap \\
\midrule
Token length & 210 [163--267] & 13 [10--18] & 73 [39--104] \\
\bottomrule
\end{tabular}
}
\end{table}

\begin{figure}[H]
    \centering
    \includegraphics[width=0.69\linewidth]{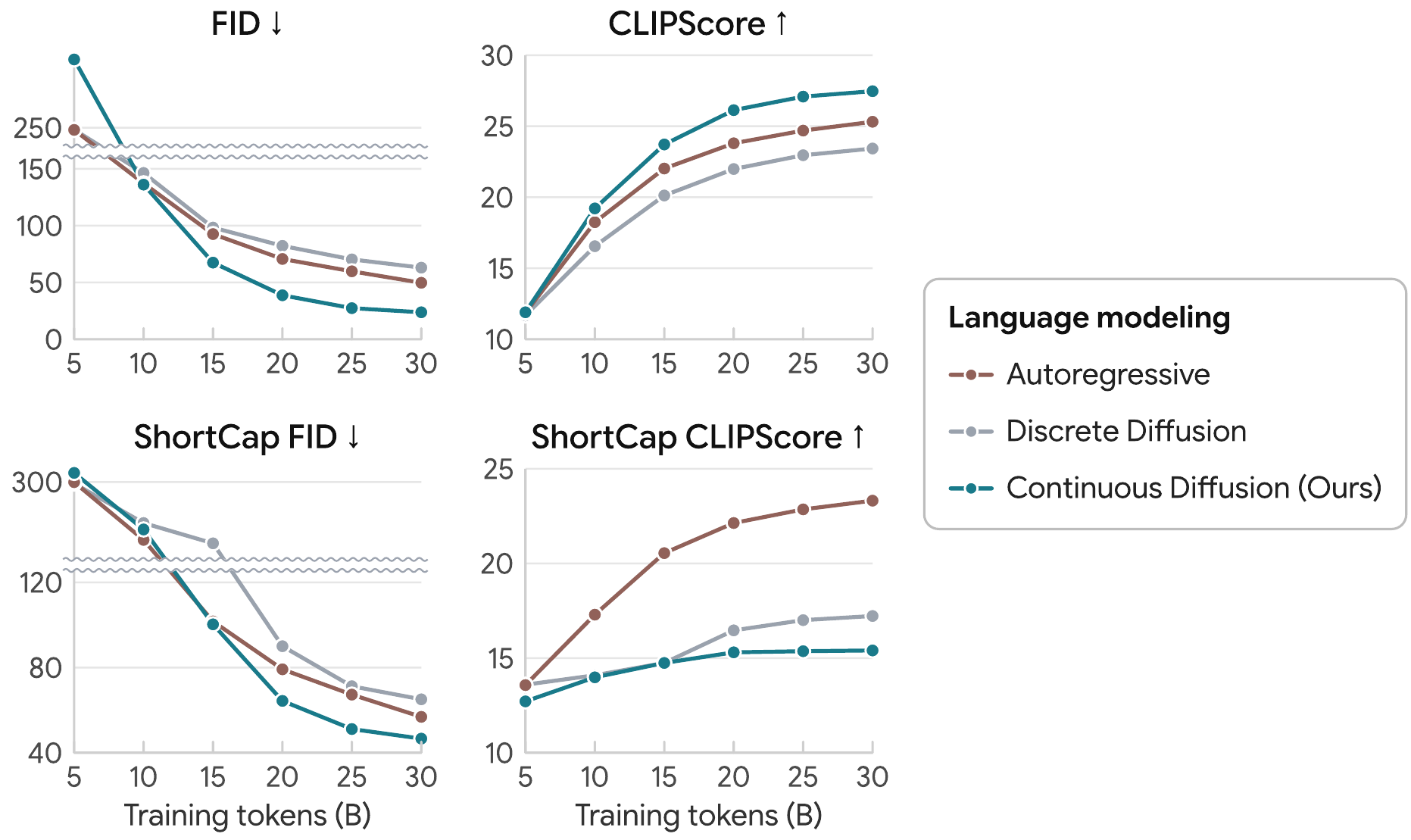}
    \caption{\textbf{Visual generation with COCO-Recap and original short COCO prompts.}
FID and CLIPScore across training token budgets. The top row uses COCO-Recap prompts (median 73 T5 tokens), the default setting of the main experiments. The bottom row (ShortCap) uses the original COCO captions (median 13 tokens). Training captions have a median length of 210 tokens (Tab.~\ref{tab:caption-length}).}
    \label{fig:t2i_fid_clip_recap}
\end{figure}

\paragraph{Evaluation prompts should match the training caption length. (Fig.~\ref{fig:t2i_fid_clip_recap})}
Both diffusion-based UMMs lose much of their text--image alignment on the original COCO prompts. At 30B training tokens, the CLIPScore of continuous and discrete diffusion drops by 12.1 and 6.2 points from COCO-Recap to COCO, respectively. Moreover, the COCO CLIPScore of continuous diffusion barely changes from 15B to 30B training tokens, while its COCO-Recap CLIPScore keeps improving. Evaluation with prompts far shorter than the training captions thus mainly measures generalization to unseen prompt lengths, rather than the text-to-image capability acquired during training. We therefore report FID and CLIPScore on COCO-Recap in the main experiments. Continuous diffusion still achieves the lowest FID on the original COCO prompts (46.61 vs.\ 56.83 for AR), suggesting that short prompts mainly impair prompt following rather than image quality.

\paragraph{Autoregressive modeling is robust to extremely short prompts (Fig.~\ref{fig:t2i_fid_clip_recap}).}
We attribute this to causal attention. Under causal attention, the $k$-th prompt token attends only to the first $k$ tokens, so a single $N$-token training caption covers every context length from 1 to $N$. A 13-token COCO prompt is thus within the condition lengths seen during training. Under bidirectional attention, which both diffusion-based UMMs use within each text segment, every prompt token attends to the entire prompt, so a 13-token prompt is processed in a way never encountered during training, where captions are far longer (Tab.~\ref{tab:caption-length}).

\FloatBarrier
\section{Continuous Diffusion Language on Visual Understanding}
\label{app:cd_visual_understanding}

\subsection{Target Caption Length Distribution}
\label{app:i2t-caption-length}
Tab.~\ref{tab:i2t-caption-length} compares the caption lengths of our visual understanding training data (DCVLM) with the reference captions of the long captioning benchmarks. Training captions are short, and the median reference lengths of both benchmarks exceed even the 99th percentile of the training caption lengths. Fewer than 0.3\% of training captions are as long as these medians, so long captioning (Sec.~\ref{sec:cd_visual_understanding}) evaluates caption generation in the far tail of the training length distribution.

\begin{table}[H]
\centering
\caption{\textbf{Target caption length in T5 tokens.} Training statistics are from a stratified random sample of 16 DCVLM shards (63,763 captioning records); benchmark statistics use all ground-truth captions of the DOCCI test split and DetailCaps-4870. The last column gives the fraction of training caption targets at least as long as the benchmark median.}
\label{tab:i2t-caption-length}
\small
\begin{tabular}{lrrrr}
\toprule
 & Median & p90 & p99 & Train $\geq$ test median \\
\midrule
DCVLM (train) & 15  & 33  & 89  & -- \\
DOCCI         & 144 & 229 & 340 & 0.28\% \\
DetailCaps    & 217 & 284 & 337 & 0.06\% \\
\bottomrule
\end{tabular}
\end{table}

\subsection{Long Captioning: Length Instruction for Autoregressive Language}
\label{app:ar-length-instruction}
Unlike the diffusion models, AR is not given the target caption length before generation, but the length can be stated in the prompt.
To do so, we add a length instruction to the default long captioning prompt, changing ``Write a detailed description of the given image.'' to ``Write a detailed description of the given image \textbf{in approximately $a$--$b$ words}.''
We evaluate long captioning in two settings (Sec.~\ref{sec:cd_visual_understanding}): the main comparison, where AR stops at EOS (Tab.~\ref{tab:umm_main}), and the length sweep, which compares all models at matched caption lengths by not sampling EOS for AR (Fig.~\ref{fig:long_captioning_length_sweep}).
For each setting, we evaluate AR on DOCCI with and without the length instruction and use the prompt that works better for AR (Tab.~\ref{tab:ar_length_instruction}).

\paragraph{Main comparison: with length instruction.}
We set the instructed length to the median reference length of each benchmark, as for the diffusion models (Sec.~\ref{sec:exp_setup}): 111--117 and 153--161 words for DOCCI and DetailCaps (130 and 189 Qwen2.5 tokens).
The instruction improves all four metrics, raising CAPTURE from 51.3 to 53.1 (Tab.~\ref{tab:ar_length_instruction}).
We therefore use the length instruction for AR in the main comparison.

\paragraph{Length sweep: without length instruction.}
Since the caption length is already fixed, the instruction can only change what AR writes within that length.
Here, the instruction asks for 53--57, 107--113, 160--169, and 214--225 words for 64, 128, 192, and 256 tokens, and lowers CAPTURE, CIDEr, and METEOR at every length (Tab.~\ref{tab:ar_length_instruction}).
It reduces repetition, but AR's rep-4 still rises steeply with caption length and stays far above that of continuous diffusion (Fig.~\ref{fig:long_captioning_length_sweep}).
We therefore use the default prompt for AR in the length sweep.
Together, these results suggest that the instruction helps AR decide when to stop, rather than what to write.

\begin{table}[H]
\centering
\setlength{\belowcaptionskip}{6pt}
\caption{\textbf{Length instruction for AR on long captioning.}
Scores are on DOCCI at 30B training tokens.
w/o and w/: without and with the length instruction.
\textit{EOS}: AR stops at EOS, with at most 256 tokens.
\textit{Fixed}: EOS is not sampled, so captions have exactly the given number of tokens, as in Fig.~\ref{fig:long_captioning_length_sweep}.
Generated token length is the median [P10--P90] in Qwen2.5 tokens.
}
\label{tab:ar_length_instruction}
\footnotesize
\setlength{\tabcolsep}{4pt}
\renewcommand{\arraystretch}{1.1}
\setlength{\dashlinedash}{1.5pt}
\setlength{\dashlinegap}{1.5pt}
\begin{adjustbox}{max width=\linewidth}
\begin{tabular}{lc|cc|ccc|cc|cc|cc}
\toprule
\multicolumn{2}{c|}{\multirow{2}{*}{\textbf{\begin{tabular}[c]{@{}c@{}}Decoding\\length\end{tabular}}}}
& \multicolumn{2}{c|}{\textbf{Generated token length}}
& \multicolumn{3}{c|}{\textcolor{UndText}{CAPTURE\,$\uparrow$}}
& \multicolumn{2}{c|}{\textcolor{UndText}{CIDEr\,$\uparrow$}}
& \multicolumn{2}{c|}{\textcolor{UndText}{METEOR\,$\uparrow$}}
& \multicolumn{2}{c}{\textcolor{UndText}{rep-4\,(\%)\,$\downarrow$}} \\
& & w/o length instr. & w/ length instr. & w/o & w/ & $\Delta$ & w/o & w/ & w/o & w/ & w/o & w/ \\
\midrule
EOS & $\le$256 & 108 [19--218] & 113 [87--144] & 51.3 & \textbf{53.1} & $+1.8$ & 3.8 & \textbf{5.7} & 10.2 & \textbf{10.6} & 12.3 & \textbf{9.7} \\
\hdashline\noalign{\vskip 1pt}
\multirow{4}{*}{Fixed}
& 64  & \multicolumn{2}{c|}{64}  & \textbf{52.7} & 51.7 & $-1.0$ & \textbf{1.9} & 1.5 & \textbf{8.9}  & 8.2  & 7.8  & \textbf{4.6}  \\
& 128 & \multicolumn{2}{c|}{128} & \textbf{54.7} & 53.8 & $-0.9$ & \textbf{7.4} & 6.5 & \textbf{12.6} & 11.8 & 18.0 & \textbf{10.2} \\
& 192 & \multicolumn{2}{c|}{192} & \textbf{54.5} & 53.1 & $-1.4$ & \textbf{2.2} & 2.0 & \textbf{13.9} & 13.3 & 29.9 & \textbf{22.2} \\
& 256 & \multicolumn{2}{c|}{256} & \textbf{54.4} & 52.9 & $-1.5$ & \textbf{0.5} & 0.4 & \textbf{13.8} & 13.4 & 44.7 & \textbf{37.9} \\
\bottomrule
\end{tabular}
\end{adjustbox}
\end{table}

\subsection{VQA Evaluation with Ground-Truth Answer Lengths}
\label{app:vqa-gt-length}
In the main VQA evaluation, Unified Continuous Diffusion generates answers of a fixed length: one token for all benchmarks except OCRBench, which uses 32 tokens (Sec.~\ref{sec:exp_setup}).
To examine how the number of denoising steps affects VQA when answers can span multiple tokens, we instead set the generation length of each sample to the token length of its ground-truth answer.
Since this setting uses ground-truth information that is unavailable at test time, its scores are not directly comparable to the main results.
We vary the number of denoising steps from 1 to 64; all other settings follow Appx.~\ref{app:eval}.

\begin{figure}[H]
    \centering
    \includegraphics[width=\linewidth]{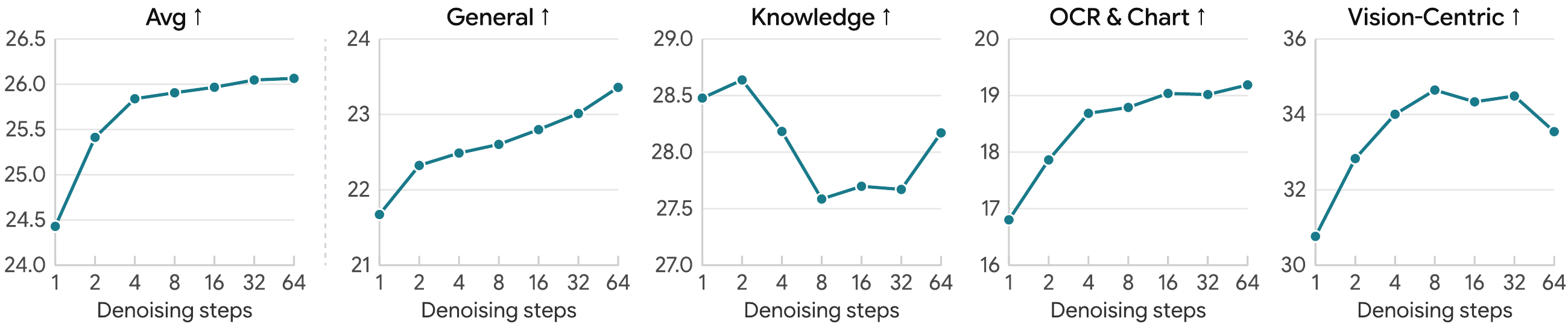}
    \caption{
        \textbf{Effect of denoising steps on VQA with ground-truth token lengths.}
        VQA performance of Unified Continuous Diffusion as a function of the number of denoising steps,
        with the generation length of each sample set to the token length of its ground-truth answer.
        }
    \label{fig:denoising_step_vqa_gt_length}
\end{figure}

\paragraph{Results.}
The average score improves with more denoising steps (Fig.~\ref{fig:denoising_step_vqa_gt_length}), with most of the gain obtained within four steps.
General and OCR \& Chart improve steadily as the number of steps increases, and Vision-Centric peaks at intermediate steps, whereas Knowledge shows no consistent trend.
Compared with the one-token setting, where VQA gains little beyond a single denoising step (Fig.~\ref{fig:denoising_step_sweep}), additional denoising steps yield larger gains when the generation length matches the ground-truth answer.

\section{Training FLOPs-Matched Comparison}
\label{app:training-flops}
Our main experiments (Sec.~\ref{sec:exp_results}) compare the three language modeling
approaches under matched training-token budgets.
However, the computational cost per token differs across
modeling approaches. To account for this difference,
we additionally compare their performance under
approximately matched training FLOPs.

\paragraph{Training FLOPs.}

Continuous diffusion requires
more FLOPs per training token than AR and discrete diffusion (Tab.~\ref{tab:training-flops}),
so its 25B-token checkpoint uses roughly the same training
FLOPs as AR and discrete diffusion at 30B tokens.
We therefore use these checkpoints for the
compute-matched comparison.

\begin{table}[H]
\centering
\caption{
\textbf{Training FLOPs across token budgets.}
Values are in units of $10^{20}$ FLOPs.
}
\label{tab:training-flops}
\small
{
\begin{tabular}{lccc}
\toprule
Training Tokens & AR & Discrete Diff. & Continuous Diff. \\
\midrule
5B  & 0.524 & 0.515 & 0.610 \\
10B & 1.048 & 1.030 & 1.219 \\
15B & 1.571 & 1.545 & 1.828 \\
20B & 2.095 & 2.059 & 2.438 \\
25B & 2.619 & 2.574 & 3.048 \\
30B & 3.143 & 3.089 & 3.657 \\
\bottomrule
\end{tabular}
}
\end{table}

\begin{table}[H]
\centering
\caption{\textbf{
Multimodal performance under approximately matched
training FLOPs.} AR and discrete diffusion are evaluated
at 30B tokens, and continuous diffusion at 25B tokens.
Evaluation settings follow Sec.~\ref{sec:exp_setup}, and
Fig.~\ref{fig:umm_comparison_main} shows the full training curves.
}
\label{tab:training-flops-matched}
\small
\resizebox{\linewidth}{!}{
{
\begin{tabular}{llccc}
\toprule
Category & Metric & AR (30B) & Discrete Diff. (30B)
& Continuous Diff. (25B) \\
\midrule
Language & PPL $\downarrow$
& \textbf{14.68} & 30.63 & 24.50 \\
\midrule
Visual Understanding & General $\uparrow$
& 23.58 & 22.97 & \textbf{24.07} \\
& Knowledge $\uparrow$
& 15.92 & \textbf{29.37} & 26.86 \\
& OCR \& Chart $\uparrow$
& \textbf{27.33} & 13.01 & 14.13 \\
& Vision-Centric $\uparrow$
& 20.84 & 29.34 & \textbf{32.53} \\
\cmidrule(l){2-5}
& Short cap.\ CIDEr $\uparrow$
& \textbf{82.05} & 77.30 & 55.45 \\
& Short cap.\ METEOR $\uparrow$
& \textbf{25.21} & 21.47 & 19.96 \\
& Short cap.\ CLIPScore $\uparrow$
& \textbf{26.30} & 24.20 & 24.90 \\
& Short cap.\ rep-4 (\%) $\downarrow$
& 2.00 & 0.01 & \textbf{0.00} \\
\cmidrule(l){2-5}
& Long cap.\ CIDEr $\uparrow$
& 4.03 & 3.26 & \textbf{5.66} \\
& Long cap.\ METEOR $\uparrow$
& 10.79 & 11.16 & \textbf{14.61} \\
& Long cap.\ CAPTURE $\uparrow$
& 50.78 & 45.64 & \textbf{54.85} \\
& Long cap.\ rep-4 (\%) $\downarrow$
& 10.16 & 61.22 & \textbf{0.31} \\
\midrule
Visual Generation & DPG $\uparrow$
& 65.16 & 59.19 & \textbf{72.97} \\
& Diff. Loss $\downarrow$
& 0.7628 & 0.7947 & \textbf{0.7218} \\
& FID $\downarrow$
& 49.72 & 63.02 & \textbf{27.39} \\
& CLIPScore $\uparrow$
& 25.31 & 23.43 & \textbf{27.09} \\
\bottomrule
\end{tabular}
}
}
\end{table}

\paragraph{Results.}

Continuous diffusion maintains the overall trends
observed in the main experiments (Tab.~\ref{tab:training-flops-matched}), achieving the
highest Vision-Centric score (32.53 vs.\ 20.84 for AR)
and the best results on all four visual generation
metrics, including DPG (72.97 vs.\ 65.16 for AR).
It also performs best on long-caption generation
across all four metrics.
Meanwhile, AR retains its advantages in language
modeling, OCR \& Chart understanding, and
short-caption generation, while discrete diffusion
achieves the highest Knowledge score.
These results confirm that the visual generation
and understanding advantages of Unified Continuous
Diffusion persist under comparable training compute,
with remaining trade-offs across tasks.

\end{document}